\documentclass{article}

\PassOptionsToPackage{numbers, compress}{natbib}

\usepackage{arxiv}

\usepackage[utf8]{inputenc} 
\usepackage[T1]{fontenc}    
\usepackage{url}            
\usepackage{booktabs}       
\usepackage{amsfonts}       
\usepackage{nicefrac}       
\usepackage{microtype}      
\usepackage{xcolor}         
\usepackage{arxiv_compat}   
\usepackage{makecell}

\usepackage{algorithm,algorithmic}

\usepackage{amsmath,amsthm,amssymb,bbm}
\usepackage{mathtools}
\usepackage{graphicx}

\usepackage{booktabs}
\usepackage{multirow}
\usepackage{graphicx}
\usepackage{tabularx}
\usepackage{array}
\usepackage{caption}
\usepackage{float}
\usepackage{pifont}
\usepackage{placeins}
\usepackage{natbib}
\usepackage{wrapfig}

\usepackage{enumitem}

\usepackage{cases}

\usepackage{booktabs}

\usepackage{microtype}

\usepackage{subfigure}
\usepackage{color}
\usepackage{appendix}

\usepackage{url}

\usepackage[colorlinks,citecolor=blue,urlcolor=blue,linkcolor=blue,linktocpage=true]{hyperref}
\usepackage[capitalize,noabbrev]{cleveref}
\crefformat{equation}{(#2#1#3)}
\crefrangeformat{equation}{(#3#1#4) to~(#5#2#6)}
\crefname{equation}{}{}
\Crefname{equation}{}{}

\crefname{definition}{\textbf{definition}}{definitions}
\Crefname{definition}{Definition}{Definitions}
\crefname{assumption}{\textbf{assumption}}{assumptions}
\Crefname{assumption}{Assumption}{Assumptions}

\definecolor{maroon}{RGB}{192,80,77}

\newtheorem{theorem}{Theorem}

\newtheorem{proposition}[theorem]{Proposition}

\newtheorem{corollary}[theorem]{Corollary}

\newtheorem{remark}[theorem]{Remark}

\newcommand{\argmin}{\mathop{\mathrm{argmin}}}
\newcommand{\argmax}{\mathop{\mathrm{argmax}}}

\def\P{\mathbb{P}}

\newcommand{\Pp}{\mathbb P}

\newcommand{\TopK}{\operatorname{TopK}}

\newcommand{\sysname}{\textsc{Gumbo}}

\title{\texorpdfstring{\sysname}{Gumbo}: Gumbel Optimized\\High-Temperature Speculative Sampling}
\renewcommand{\shorttitle}{\sysname{}: Gumbel Optimized High-Temperature Speculative Sampling}
\date{}

\author{
Jonah Yi$^{1, 2}$ \quad Daniel Y. Fu$^{1, 2}$ \quad Yu-Xiang Wang$^{1}$\\
$^{1}$University of California, San Diego \quad $^{2}$Together AI\\
\texttt{\{jwy010,danfu,yuxiangw\}@ucsd.edu}
}

\usepackage{etoolbox}
\usepackage{afterpage}
\makeatletter
\patchcmd{\@toptitlebar}{\vskip 0.25in}{\vskip 0.18in}{}{}
\patchcmd{\@bottomtitlebar}{\vskip 0.29in}{\vskip 0.18in}{}{}
\patchcmd{\@maketitle}{\vskip 0.4in \@minus 0.1in}{\vskip 0.15in \@minus 0.05in}{}{}
\patchcmd{\@maketitle}{\vskip 0.2in}{\vskip 0.1in}{}{}
\makeatother
\newlength{\gumbosavedparskip}
\newlength{\gumbosavedtextfloatsep}
\AtBeginDocument{%
  \setlength{\parskip}{3.8pt}%
  \setlength{\textfloatsep}{12pt plus 2pt minus 3pt}%
}
\newcommand{\gumboRestoreSpacing}{%
  \setlength{\parskip}{\gumbosavedparskip}%
  \setlength{\textfloatsep}{\gumbosavedtextfloatsep}%
}

\begin{document}

\maketitle

\begin{abstract}
Speculative sampling is a widely used method for losslessly accelerating Large Language Model (LLM) inference. State-of-the-art speculative sampling methods (e.g. EAGLE series) use a dynamic draft tree where the draft tree structure is adjusted based on context with drafter temperature implicitly set to $T=0$, i.e. greedy drafting. However, greedy drafting performs poorly as the temperature of the target model increases. Moreover, we show that naively instantiating the dynamic draft-tree with drafter temperature $T>0$ leads to an incorrect distribution. Exact fixes exist, but naively recovering the reranked draft distribution is computationally prohibitive, requiring $O(|\mathcal{V}|^k)$ computation, where $\mathcal{V}$ and $k$ denote vocabulary and number of child nodes. We address these limitations by introducing \sysname{}, a new speculative sampling algorithm designed for high-temperature settings that uses only $O(|\mathcal{V}|)$ compute. \sysname{} is \textit{drafter-invariant} in that it does not require the draft distribution during verification. Additionally, \sysname{} increases the average acceptance length and speedup by expanding and reranking the dynamic draft tree based on Gumbel scores rather than draft probabilities. At the heart of \sysname{} is a multi-draft generalization of the communication-free coupling principles and Gumbel sampling of \citet{daliri2025couplingcommunicationdrafterinvariantspeculative}, which is of independent interest. Replacing EAGLE-3's speculative sampler with \sysname{} results in up to a +20.5\% increase in speedup at a temperature of 1.0 across four models and five datasets, without altering the draft model.
\end{abstract}

\section{Introduction}

Speculative sampling is a popular method for losslessly accelerating LLM inference \cite{speculativedecoding,narasimhan2024fastercascadesspeculativedecoding,sun2023spectr,xia2024unlockingefficiencylargelanguage,yan2025decodingspeculativedecoding}. It samples draft tokens using a smaller draft model during the drafting
stage, then chooses to accept or reject each of these tokens \emph{in parallel} using the original target model during the verification stage \cite{chenspeculativesampling,speculativedecoding,stern2018blockwiseparalleldecodingdeep}. Speedup is determined by the amount of draft tokens accepted, and to maximize this speedup, methods aim to improve the average amount of tokens accepted (i.e. average acceptance length) \cite{medusa, speculativedecoding, eagle2}.

\noindent\textbf{Notations.} We use $\mathcal{V}$ to denote the vocabulary and $|\mathcal{V}|$ to denote the vocabulary size.
$x$ and $y$ denote the draft and target token.
$p_v \coloneqq p(v)$ and $q_v \coloneqq q(v)$ are shorthand for $y=v$ and $x=v$ where $x$ and $y$ are drawn from the draft and target distribution.
$G = (G_v)_{v\in \mathcal{V}}$ denotes Gumbel noise with $G_v \stackrel{\text{i.i.d.}}{\sim} \text{Gumbel}(0,1)$.
$L$ denotes the maximum number of accepted tokens in a speculative step.
$k$ denotes the branching factor.

The temperature $T$ of the target or drafter perturbs the corresponding target distribution $p$ or draft distribution $q$ to be sharper or flatter \cite{ouyang-etal-2024-temperature}. To avoid notational clutter, we write $p$ and $q$ instead of $p_T$ and $q_T$, except when needed to be made explicit, e.g. $p_{T=1.0}$. Note that when sampling tokens in a greedy setting ($T=0.0$), instead of perturbing the distribution with temperature and sampling, greedy sampling \cite{eagle2} finds the argmax or argmax top-k of the logits instead (Algorithm~\ref{Greedy multi-round speculative sampling drafting}).

\noindent\textbf{Naive verification in speculative sampling and greedy drafting.}
In its simplest form, the drafting stage involves a recursive sampling of the drafter $q(\text{next token}|\text{prefix})$, which generates draft tokens $x_{t+1},...,x_{t+L}$ starting from the current frontier $\text{prefix}=x_{\leq t}$. Verification then samples $y_{t+\ell}\sim p( \text{next token}|x_{< t+\ell})$ for $\ell = 1,...,L$ in parallel and accepts every $y_{t+\ell}$ until the first $\ell$ such that $y_{t+\ell} \neq x_{t+\ell}$.  When the draft distribution $q$ is greedy, i.e., one token has probability $1$, all others $0$, this naive acceptance rule is optimal. 

\noindent\textbf{Speculative sampling, enhanced acceptance rate, and coupling.} When $q$ is not greedy, however, this naive verification approach can be strictly improved by ``speculative sampling'' -- a rejection-sampling-like idea introduced by \citet{speculativedecoding}, i.e., accept $y_{t+\ell} = x_{t+\ell}$ if $q(x_{t+\ell}|x_{<t+\ell}) \leq p(x_{t+\ell}|x_{<t+\ell})$,  otherwise reject with probability $1-p(x_{t+\ell}|x_{<t+\ell})/q(x_{t+\ell}|x_{<t+\ell})$ and sample $y_{t+\ell}$ from a residual distribution $p'(x) = norm(max(0, p(x)-q(x)))$. To see the latter is better for non-greedy $q$,  consider the case when $p = q = \mathrm{uniform}(\mathcal{V})$.  The naive verification accepts with probability $1/|\mathcal{V}|$, while speculative sampling accepts with probability $1$. 

The key idea behind speculative sampling is to not sample $y_{t+\ell}$ independently from $p( \text{next token}|x_{< t+\ell})$, but rather sample it from a conditional distribution $\pi( y |x = x_{t+\ell})$ where $\pi$ is a joint distribution of two random variables $x,y$ satisfying $\pi(y)=\sum_x \pi(x,y) = p( \text{next token}|x_{< t+\ell})$ and $\pi(x)=\sum_y \pi(x,y) = q( \text{next token}|x_{< t+\ell})$. This is known as a \emph{coupling}. The naive verification approach chooses $\pi(x,y) = q(x)p(y)$, while speculative sampling implicitly uses the \emph{optimal} joint distribution $\pi$ such that $\pi(x = y)$ (i.e., the acceptance probability by the naive verification) is maximized. Specifically, the optimal acceptance probability $\pi(x=y) = 1- \mathrm{TV}(p,q)$.

Notice that if the drafter $q$ is greedy (one can always make any drafter $q$ greedy by choosing temperature $= 0$) then the naive approach that takes $x=q_{greedy}, y\sim p$ and accepts if $ y = x$ is trivially optimal, but the $\mathrm{TV}(p,q_{greedy})$ might be significantly larger than $\mathrm{TV}(p,q)$ especially when the target $p$ has higher entropy. 

\noindent\textbf{High temperature settings.}
The higher entropy setting matters in practice because several workloads rely on stochastic decoding to generate diverse candidates, including RL rollouts, self-consistency, test-time search, best-of-N generation, and synthetic-data generation.
For example, InstructGPT \citep{ouyang2022training} used $T=1$ for PPO rollouts, Self-Consistency \citep{wang2022self} samples multiple independent reasoning paths, and the ReAct \citep{yao2022react} evaluation includes a CoT-SC baseline that samples 21 trajectories at $T=0.7$.
These examples establish the practical relevance of stochastic decoding, although they do not imply that every such workload has high token-level entropy.

\noindent\textbf{Greedy dynamic draft trees.} 
State-of-the-art (SOTA) speculative sampling methods go well beyond a single chain of draft tokens. 
A common configuration is to use greedy drafting to build a draft tree with branching factor $k$, then dynamically prune the draft tree so the total number of tokens to verify in parallel is bounded by $N$ \cite{eagle2, eagle3,liu2025heterospecleveragingcontextualheterogeneity,zhang2025learningharmonizedrepresentationsspeculative}. The dynamic pruning is done by a reranking algorithm that reorders draft tokens based on draft probability \cite{eagle2}.
This approach, which we call the \emph{dynamic draft tree with greedy drafters}, is implemented on
SGLang and appears in subsequent extensions that adapt the draft-tree depth dynamically \cite{brown2024dynamicdepthdecodingfaster, zheng2025faster}, as well as in speculative decoding methods that orthogonally improve drafting and verification \cite{hu2026griffin, weng2026traversal, zhao2025fr}.

 
\noindent\textbf{``Why greedy drafting?''}
Existing work does not fully explain why SOTA speculative samplers use greedy drafting rather than the original speculative sampling method, which is more general and can achieve a higher acceptance probability. One hypothesis is that the practical workloads involve target distributions $p$ that are mostly low-entropy and nearly greedy --- but the stochastic workloads above show that is not always the case.
Another hypothesis is that it is more difficult to derive the corresponding optimal coupling that is compatible with ``dynamic draft trees''.


We investigate these two hypotheses. In Section~\ref{section:Limitations of Greedy Drafting}, we confirm (by theory and simulated experiments) that when the target temperature increases, dynamic draft trees with greedy drafters perform significantly worse. We show greedy drafting's acceptance rate is bounded by the target model's maximum probability, which naturally decreases with temperature (Proposition \ref{thm:greedy decreases with temperature}).

In Section~\ref{section:Limitations of Non-Greedy Drafting in Dynamic Draft Trees}, we show that speculative sampling with a non-greedy drafter and dynamic draft trees are not compatible. 
In order to implement the original speculative sampling algorithm, we need the full probability distribution of every draft token in the draft-tree. They are easy to obtain if the draft tree is not pruned \cite{ankner2024hydrasequentiallydependentdraftheads, medusa, eagle}, but become more complex if the tree is dynamically pruned using modern techniques. We prove that it takes $O(|\mathcal{V}|^k)$ time to compute them by naive exact enumeration (Proposition~\ref{thm:naive computation is exponential}). On the other hand, if we ignore this issue and simply run speculative sampling with the drafter probability naively, then we are no longer sampling from the correct target distribution (Section~\ref{section:Limitations of Non-Greedy Drafting in Dynamic Draft Trees}).

\begin{figure}
  \centering
  \includegraphics[width=\columnwidth]{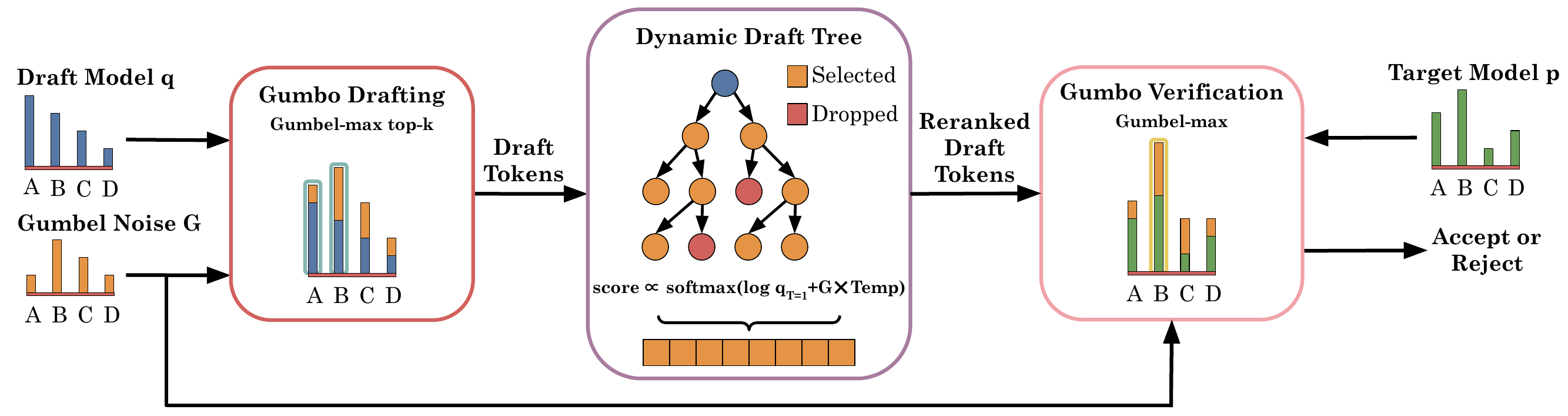}
  \caption{Visual representation of \sysname{}. \sysname{} drafting samples its draft tokens using the Gumbel-max top-$k$ of the draft distribution with presampled Gumbel noise, the dynamic draft tree reranks draft tokens based on their softmax Gumbel score, and \sysname{} verification accepts the draft token which is the Gumbel-max of the target distribution (or rejects all the draft tokens and samples the Gumbel-max token instead) using the target distribution and the same Gumbel noise used for \sysname{} drafting. Note that \sysname{} verification does not require the draft distribution. }
  \label{fig:Gumbo}
\end{figure}

\noindent\textbf{A summary of our results.}
We introduce \sysname{} --- a new speculative sampler that uses a different ``coupling'' method inspired by the Gumbel-softmax trick (see Figure \ref{fig:Gumbo}). The ``drafter-invariant'' property of \sysname{} allows us to use any temperature $T>0$ in the drafting distribution $q$ while retaining the statistical and system benefits of dynamic draft trees. The samples remain \emph{provably correct} in sampling from the target distribution while using only $O(|\mathcal{V}|)$ computation. The implementation of \sysname{} is almost identical to the greedy drafting, and is therefore deployable in existing systems with minimal changes.

\sysname{} is supported by strong theoretical guarantees and thorough empirical evaluation. 
\begin{itemize}[leftmargin=*, itemindent=0pt]
\item \textbf{Theory:} In Section~\ref{section:Gumbo}, we analyze the properties of $k$-draft \sysname{}. 
\begin{itemize}
    \item \textbf{\sysname{} verification} We show that the $k$-draft \sysname{} drafting distribution is equivalent to a Plackett-Luce distribution (a.k.a.``exponential races'') which allows us to write the exact acceptance probability in an analytical form. The formula can then be computed explicitly using a dynamic programming algorithm. Unlike in greedy-sampling where the acceptance probability is capped at $\max_{\text{distinct} \{w_1,...,w_k\}} \sum_{i\in [k]}p(w_i)$, the acceptance probability of $k$-draft \sysname{} monotonically increases as $k$ increases and can reach $1$ if (1) $p=q$ or (2) $k= |\mathcal{V}|$. 
    \item \textbf{Optimal verification} We 
    also characterize the optimal coupling of the $k$-draft \sysname{} proposal distribution, which is a solution to a certain max-flow/min-cut problem over the Plackett-Luce Top-$k$ set \citep{hu2025towards}. This generalizes the results of \citet{daliri2025couplingcommunicationdrafterinvariantspeculative} for $k=1$ and the results of \citet{sun2023spectr} from i.i.d. sampling to sampling without replacement. Through simulation, we show that simple $k$-draft \sysname{} verification is only slightly suboptimal compared to the computationally infeasible optimal coupling, and that for moderate $k$ it often gives higher acceptance probability compared to the optimal SpecTr \cite{sun2023spectr} that uses the i.i.d. $k$-drafts.
\end{itemize}
\item \textbf{Experiments:} We implement \sysname{} in production-level LLM inference systems and conduct a thorough empirical evaluation. These results are reported in Section~\ref{section:Experiments}. Specifically:
\begin{itemize}
    \item \textbf{Performance in high-temperature:} We show that \sysname{} improves the acceptance rate in high-temperature settings compared to EAGLE-3 and speeds up LLM inference by up to +20.5\% and outperforms EAGLE-3 across 13/20 settings (four models and five datasets) when the temperature is 1.0.
    \item \textbf{Performance in SGLang:} By integrating \sysname{} into SGLang, we show \sysname{}'s compatibility with a production inference framework and improved performance relative to EAGLE-3.
    \end{itemize}
\end{itemize}

\textbf{Related work:} Our work builds upon numerous existing works on speculative decoding \citep{daliri2025couplingcommunicationdrafterinvariantspeculative,speculativedecoding,eagle,eagle2,eagle3,sun2023spectr}. Specifically, the Gumbel sampling method and its draft-invariance property were first introduced by \citet{daliri2025couplingcommunicationdrafterinvariantspeculative}, then generalized to multi-draft variants by \citet{rowan2026listleveldistributioncouplingapplications} and \citet{kobus2025speculative}. The approach of \citet{rowan2026listleveldistributioncouplingapplications} is very different from ours as it uses i.i.d. drafts. Our k-draft \sysname{} is essentially the same as the ``exponential races speculative decoding'' (ERSD) method in \citep{kobus2025speculative} due to the equivalence of Gumbel Top-$K$ and exponential races.
Our main theoretical contribution is an exact formula of the acceptance rate for $k\geq 1$ rather than conservative bounds. 

Beyond Gumbel sampling, \citet{hu2025towards} studied the optimal $k$-draft speculative decoding, which generalizes the optimal transport-framework of \citet{sun2023spectr} by also considering ``without replacement'' sampling.
Our characterization of the optimal coupling for \sysname{} (Theorem \ref{thm:optimal-coupling}) follows their max-flow/min-cut formulation.
Their method has a higher acceptance rate than ours, but is more computationally complex to implement. In particular, the optimal method is not drafter-invariant and, outside of special cases (the objective function is q-convex), requires exponential (in $k$) time to compute, whereas \sysname{}'s drafter-invariant coupling requires only $O(|V|)$ time. To the best of our knowledge, we are the first to enable non-greedy drafting with dynamic draft trees \citep{eagle2} while maintaining both efficiency and correctness. On the system front, we are also the first to integrate a drafter-invariant speculative decoding method into a realistic LLM inference tool \citep{sglang}.

\section{Limitations of greedy drafting and dynamic draft trees}
\label{section:Limitations of greedy drafting and dynamic draft trees}

In this section, we explore the limitations of greedy drafting (Section~\ref{section:Limitations of Greedy Drafting}) and drafting with temperature in dynamic draft trees (Section~\ref{section:Limitations of Non-Greedy Drafting in Dynamic Draft Trees}).
We show that greedy drafting causes speculative samplers to perform worse as temperature increases, but drafting with temperature using dynamic draft trees and naively recovering the draft distribution is computationally infeasible because it requires $O(|\mathcal{V}|^k)$ computational operations to maintain losslessness.

\subsection{Limitations of greedy drafting}
\label{section:Limitations of Greedy Drafting}

\begin{figure}
  \centering
  \includegraphics[width=\columnwidth]{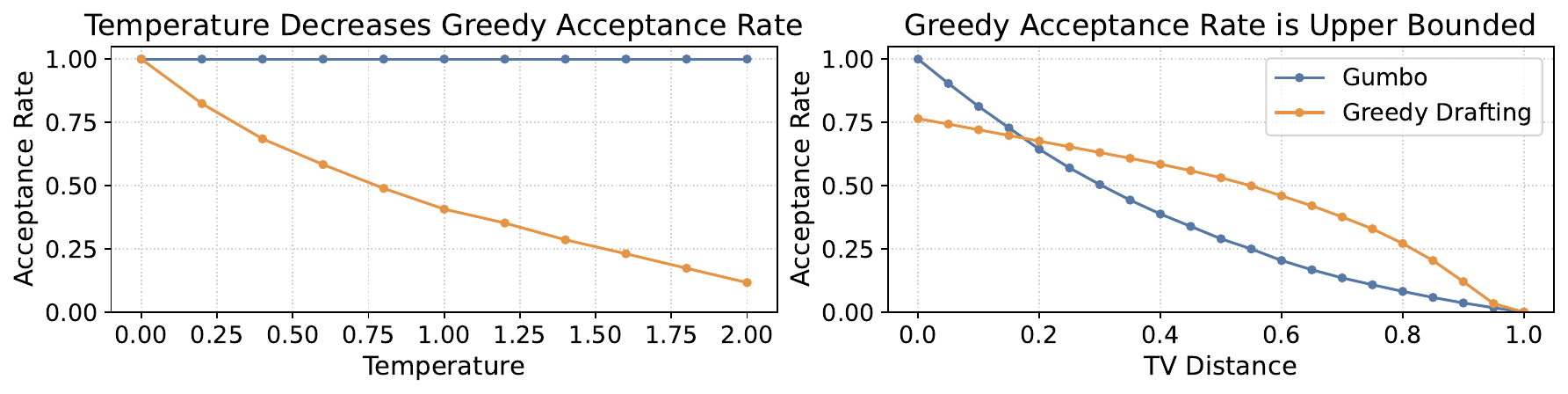}
  \caption{Comparing greedy drafting and \sysname{} across temperature and TV distance. }
  \label{fig:greedy vs temp}
\end{figure}

As shown in Algorithm \ref{Greedy multi-round speculative sampling verification}, the greedy drafting verification algorithm's acceptance rate is only dependent upon the target probability of the draft token. This dependence leads to greedy drafting's probability of acceptance being bounded by the maximum probability of the target distribution.
As temperature increases, the distribution becomes flatter and the upper bound of a probability naturally decreases. Thus, the upper bound of acceptance rate for greedy drafting is bound to decrease as temperature increases as well.


\begin{proposition}
\label{thm:greedy upper bounded}
Assume Algorithm~\ref{Greedy multi-round speculative sampling verification} verifies distinct draft candidates $x_1,\dots,x_k$ under target distribution $p$.
Then the unconditional probability that the algorithm accepts any draft candidate satisfies  $\Pr[\text{Flag}=\mathrm{True}] \le  \max_{\text{distinct} \{w_1,...,w_k\}} \sum_{i\in [k]}p(w_i).$
\end{proposition}


\begin{proposition}
  \label{thm:greedy decreases with temperature}
  Given a target probability distribution $p$ that is not uniform on its support, and 
  $1 \leq k < |\mathrm{supp}(p)|$. Then the upper bound $B_k(T)
    =
    \max_{\text{distinct} \{w_1,...,w_k\}}
    \sum_{i=1}^k p_T(w_i)$
  from Proposition~\ref{thm:greedy upper bounded} strictly decreases as the
  temperature $T$ increases.
\end{proposition}

Proofs of these propositions are detailed in Section~\ref{section:Greedy Speculative Sampling Proofs}.

Note that the acceptance probability may be $\ll 1$ even if the draft $q$ and target $p$ are the same.

There is a common understanding that draft-target alignment is central to acceptance rate \cite{zhou2024distillspecimprovingspeculativedecoding}, but these properties of greedy drafting break this notion. We explore this further with two experiments that measure greedy drafting's acceptance rate across temperature and draft-target alignment, shown in Figure \ref{fig:greedy vs temp}. The left graph shows that greedy drafting decreases in acceptance rate with an increase in temperature, even when the draft model is equivalent to the target model. The right graph shows that greedy drafting is upper-bounded by the maximum probability even as the draft and target models get extremely close in TV distance. 


\subsection{Limitations of non-greedy drafting in dynamic draft trees}

\label{section:Limitations of Non-Greedy Drafting in Dynamic Draft Trees}

Dynamic draft trees rerank their draft tokens before verification, which is guaranteed to alter the probability distribution of the first draft token verified. Given this property, any dynamic draft tree sampling drafters with temperature will need to at least recover the altered distribution of the first candidate. However, doing so naively requires an exponential amount of compute.


\begin{proposition}
\label{thm:reranking generally alters probability}
Let \(q\) be a non-greedy draft distribution, let $x_{1,\cdots,k}$ be \(k>1\) tokens sampled without replacement from \(q\), and let $X \coloneqq \text{argmax}_{x \in \{x_{1,\cdots,k}\}} q(x)$
denote the first draft token after reranking the sampled tokens by draft probability with ties broken by any fixed deterministic rule.
Then \(X\) does not follow the original draft distribution \(q\); that is, $X \not\sim q.$
\end{proposition}


\begin{proposition}
\label{thm:naive computation is exponential}
Let \(q\) be a non-greedy draft distribution, let $x_{1,\cdots,k}$ be \(k>1\) tokens sampled without replacement from \(q\), and let \(X\) denote the first draft token after reranking the sampled tokens by draft probability: $X \coloneqq \text{argmax}_{x \in \{x_{1,\cdots,k}\}} q(x)$
with ties broken by any fixed deterministic rule.

Then, for any \(v\in\mathcal{V}\),
\[
\Pr(X=v)
=
\sum_{\substack{x_{1,\cdots,k}\in \mathcal{V}_{\neq}^k\\
v=\text{argmax}_{x\in x_{1,\cdots,k}} q(x)}}
\Pr(X_1=x_{1},\ldots,X_k=x_{k}),
\]
where $\mathcal{V}_{\neq}^k
\coloneqq
\{x_{1,\cdots,k}\in\mathcal{V}^k : x_{i}\neq x_{j} \text{ for } i\neq j\}.$

A naive exact computation of this marginal by direct enumeration therefore sums over
\[
\left|\mathcal{V}_{\neq}^k\right|
=
\frac{|\mathcal{V}|!}{(|\mathcal{V}|-k)!}
\]
ordered draft samples, which is \(O(|\mathcal{V}|^k)\).
\end{proposition}

Detailed proofs and an example of how the marginal distribution of the first candidate is altered are shown in Section~\ref{section:Dynamic Draft Tree Proofs}.

\begin{table}[t]
\caption{Comparison of drafting methods on a dynamic draft tree.}
\label{tab:gumbo-complexity}
\centering
\renewcommand{\arraystretch}{1.05}
\setlength{\tabcolsep}{4pt}

\begin{tabularx}{\linewidth}{
>{\raggedright\arraybackslash}X
>{\centering\arraybackslash}p{0.18\linewidth}
>{\centering\arraybackslash}p{0.16\linewidth}
>{\centering\arraybackslash}p{0.16\linewidth}}
\toprule
\textbf{Method}
& \textbf{Complexity}
& \textbf{Draft Time}
& \textbf{Lossless} \\
\midrule
Greedy drafting
& $O(|\mathcal{V}|)$
& 0.106 ms
& \checkmark \\
Temp. drafting w/ resampling (naive)
& $O(|\mathcal{V}|^k)$
& 124.140 s
& \checkmark \\
Temp. drafting w/o resampling
& $O(|\mathcal{V}|)$
& 0.107 ms
& \ding{55} \\
\sysname{}
& $O(|\mathcal{V}|)$
& 0.173 ms
& \checkmark \\
\bottomrule
\end{tabularx}
\end{table}

Table~\ref{tab:gumbo-complexity} shows the computational infeasibility of non-greedy dynamic draft trees empirically,
though the setting has significantly fewer child nodes ($k=2$, EAGLE-2 \cite{eagle2} defaults to $10$) to obtain results in a timely manner. As shown, drafting with temperature with resampling results in a substantial increase in computational time, whereas not recovering the draft distribution is no longer lossless.

\section{\sysname{}: speculative sampling for high temperature}

\label{section:Gumbo}
In this section, we introduce \sysname{}, a drafter-invariant speculative sampling algorithm designed for high temperature. We propose our drafting and verification algorithm (Section~\ref{section:Gumbo Drafting and Verification}). We analyze \sysname{}'s storage and compute requirements and its acceptance rate (Section~\ref{section:Gumbo Computation Complexity & Acceptance Rate}). We then calibrate dynamic draft trees to prioritize tokens more likely to be accepted with \sysname{} (Section~\ref{section:Gumbo Calibrated Dynamic Draft Tree}).

\subsection{\sysname{} drafting \& verification}
\label{section:Gumbo Drafting and Verification}

As seen in Algorithm~\ref{alg:gumbo-drafting}, \sysname{} drafting chooses its $k$ draft tokens for verification by finding the Gumbel-max top-$k$ of the draft distribution $q$ and Gumbel noise $G$. By doing so, \sysname{} provably samples from the draft distribution with the appropriate temperature.

\begin{proposition}
\label{thm:gumbo drafting}
  The output distribution of output tokens $x_{1,\cdots,k}$ of Gumbo multi-round drafting (Algorithm \ref{alg:gumbo-drafting}) is distributed as a sample of $k$ tokens drawn without replacement from the draft distribution $q$ [Theorem~1 of \citet{Kool2019StochasticBA}].
\end{proposition}

As seen in Algorithm~\ref{alg:gumbo-verification}, during \sysname{} verification, a single target token $y$ is chosen by finding the Gumbel-max of the target distribution $p$ and the same Gumbel noise $G$ used for drafting. Any draft token $x_{1,\cdots ,k}$ equivalent to $y$ is accepted and returned, and if no such draft token exists, they are all rejected and $y$ is returned instead. Even though \sysname{} verification does not use the draft distribution for rejection and renormalization like standard speculative sampling, it still losslessly outputs the original target distribution.

\begin{proposition}
\label{thm:gumbo verification}
  Let $y$ denote the token output of Gumbo multi-round verification (Algorithm~\ref{alg:gumbo-verification}). Then $y \sim p$. Moreover, Gumbo multi-round verification is \textit{drafter-invariant} \cite{rowan2026listleveldistributioncouplingapplications}, i.e., the verification algorithm does not require the draft probabilities as inputs.
\end{proposition}

\afterpage{%
\begin{figure*}[t]
\centering

\begin{minipage}[t]{0.49\textwidth}
\hrule height .8pt depth 0pt
\vspace{2pt}
\refstepcounter{algorithm}
\noindent\textbf{Algorithm~\thealgorithm~\sysname{} multi-round drafting}
\label{alg:gumbo-drafting}
\vspace{2pt}
\hrule
\vspace{2pt}
\begin{algorithmic}
  \STATE {\bfseries Input:} Draft distribution $q$, the same i.i.d. Gumbel R.V. $G \sim \mathrm{Gumbel}(0,1)$ used for verification.
  \STATE {\small $x_{1,\ldots,k} \gets \operatorname{arg-top\_k}_{w\in \mathcal{V}}(\log q_w + G_w )$}
    \STATE \RETURN $x_{1,\cdots ,k}$
\end{algorithmic}
\vspace{2pt}
\hrule
\end{minipage}
\hspace{0.00\textwidth}
\begin{minipage}[t]{0.49\textwidth}
\hrule height .8pt depth 0pt
\vspace{2pt}
\refstepcounter{algorithm}
\noindent\textbf{Algorithm~\thealgorithm~\sysname{} multi-round verification}
\label{alg:gumbo-verification}
\vspace{2pt}
\hrule
\vspace{2pt}
\begin{algorithmic}
  \STATE {\bfseries Input:} {\small Target distribution $p$, samples $x_{1,\cdots,k}$, the same i.i.d. Gumbel RVs $G \sim \mathrm{Gumbel}(0,1)$ used for drafting.}
  \STATE $y \gets \operatorname{argmax}_{w\in \mathcal{V}}(\log p(w) + G_w)$
  \STATE \RETURN $\left(\mathbf{True}\{y \in \{x_1,\dots,x_k\}\},\, y\right)$
\end{algorithmic}
\vspace{2pt}
\hrule
\end{minipage}
\end{figure*}%
}

Intuitively, \sysname{} drafting is equivalent to sampling with temperature, and \sysname{} verification retains losslessness and is strongly drafter invariant due to the Gumbel-max trick, which states that taking the argmax of Gumbel scores (log probabilities + Gumbel noise) is equivalent to sampling from the same distribution, and the Gumbel-max-$k$ trick, which states that taking the argmax top-k of the same scores is equivalent to sampling without replacement. Detailed proofs are given in Section~\ref{section:Gumbo Proofs}.

The main benefit of drafter-invariance is that, unlike standard speculative decoding, \sysname{} does not need to recover the draft distribution for verification. This benefit is negligible for speculative decoding with static draft chains and draft trees, but is the key to enabling speculative decoding with temperature for dynamic draft trees. As shown in Section \ref{section:Limitations of greedy drafting and dynamic draft trees}, a dynamic draft tree that is not drafter-invariant either needs to be greedy and have a bounded acceptance rate, or recover the draft distribution, which takes $O(|V|^k)$ time by naive enumeration.



\subsection{\sysname{} computation complexity \& acceptance rate}
\label{section:Gumbo Computation Complexity & Acceptance Rate}

The most complex operation in \sysname{} drafting and verification is computing the Gumbel-max top-$k$ and the Gumbel-max. Thus, \sysname{} drafting and verification have only $O(|\mathcal{V}|)$ storage and computational complexity, as proven in Section~\ref{section:Gumbo Proofs}. Analyzing \sysname{} drafting and verification, we also find that it has a computable exact acceptance rate.

\begin{proposition}
  \label{thm:gumbo complexity}
  Gumbo drafting (Algorithm~\ref{alg:gumbo-drafting}) and verification (Algorithm~\ref{alg:gumbo-verification}) both have $O(|\mathcal{V}|)$ storage and computational complexity.
\end{proposition}

\begin{theorem}[Exact acceptance rate]
\label{thm:exact-accept-rate}
Let $x_{1:k}$ be drawn from Algorithm~\ref{alg:gumbo-drafting} with input $q$ and $y$ be returned by Algorithm~\ref{alg:gumbo-verification} with $p$. Let the Gumbel noise sequence passed into Algorithm~\ref{alg:gumbo-drafting} and Algorithm~\ref{alg:gumbo-verification} be shared, then
\begin{align}
    A_k(p,q)
    &:=\P[y\in x_{1:k}] \notag\\
    &=
    \sum_{i=1}^{|\mathcal{V}|}
    \int_0^\infty
    e^{-t}
    \left[
    \sum_{\substack{A\subseteq H_i\\ |A|\le k-1}}
    \prod_{j\in A}
    \left(e^{-\alpha_{ij}t}-e^{-\beta_{ij}t}\right)
    \prod_{j\in H_i\setminus A}e^{-\beta_{ij}t}
    \prod_{\substack{j\notin H_i\\ j\neq i}}e^{-\alpha_{ij}t}
    \right]dt,
    \label{eq:main-exact-integral}
\end{align}
where $\alpha_{ij},\beta_{ij},H_i$ are defined for distinct $i,j\in[|\mathcal{V}|]$ ($p,q$ be the target and draft distribution) as
\[
    \alpha_{ij}=\frac{p_j}{p_i},
    \qquad
    \beta_{ij}=\frac{q_j}{q_i},
\]
and define the set of items that can precede $i$ in the draft ranking conditional on $y=i$:
\[
    H_i
    =
    \left\{j\neq i:\frac{q_j}{p_j}>\frac{q_i}{p_i}\right\}
    =
    \left\{j\neq i:\beta_{ij}>\alpha_{ij}\right\}.
\]
\end{theorem}

The proof is deferred to Appendix~\ref{sec:gumboK}.

The expression of the acceptance rate is complex but exact. It is also explicitly computable through dynamic programming (see \eqref{eq:exact-generating} and Algorithm~\ref{alg:gumbel-exact}). $A_K(p,q)$ is a strict generalization of the results in \citet{daliri2025couplingcommunicationdrafterinvariantspeculative}:  When choosing $k=1$, it recovers the expression from the proof of Theorem 3 in \cite{daliri2025couplingcommunicationdrafterinvariantspeculative}
$
    A_1(p,q)
    =
    \sum_{i=1}^n
    \left(
    \sum_{j=1}^n
    \max\left\{\frac{p_j}{p_i},\frac{q_j}{q_i}\right\}
    \right)^{-1},
$
which satisfies that 
$$
\mathrm{TV}(p,q) \leq 1-A_1(p,q) \leq  \frac{2\mathrm{TV}(p,q)}{1+\mathrm{TV}(p,q)}.
$$
As $k$ increases, the acceptance probability increases monotonically, and when $k=|\mathcal{V}|$, the acceptance rate $=1$. 

\begin{figure}[t] \centering \includegraphics[width=0.6\textwidth]{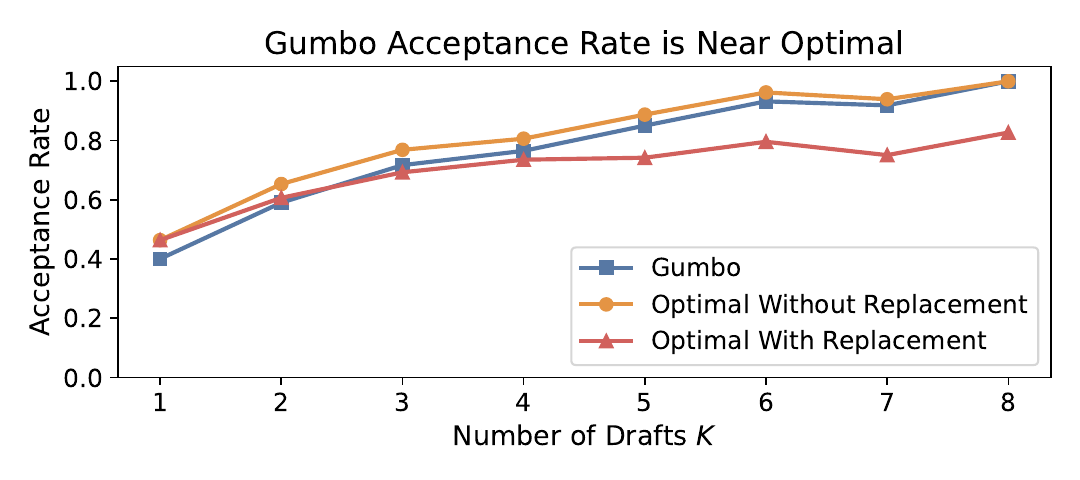} \caption{Comparison of without-replacement shared-Gumbel acceptance with both optimal benchmarks. The experiments use $|\mathcal{V}|=8$, independent Dirichlet$(0.7)$ pairs $(p,q)$, and $30$ trials per value of $k$. The shared-Gumbel without-replacement method is not optimal for the without-replacement law, but for moderate and large $k$ it often exceeds the optimal acceptance attainable by any coupling whose draft tokens are sampled i.i.d. with replacement.} \label{fig:with-replacement-comparison} \end{figure}

A comparison of $A_k(p,q)$ for our \sysname{} verification in Algorithm~\ref{alg:gumbo-verification} with the theoretical-optimal verification method for \sysname{} drafting \footnote{Described and analyzed in Section~\ref{sec:optimal_topk} as the solution to a max-flow min-cut problem.} is given in Figure~\ref{fig:with-replacement-comparison}. The result suggests that even though our method is straightforward to implement, its acceptance rate is close to being optimal. Note that computing the optimal coupling also requires exponential (in $k$) compute, making it computationally infeasible in practice. Lastly, \sysname{} drafting can be viewed as a ``sample without replacement'' counterpart of SpecTr \citep{sun2023spectr}'s sampling with replacement method. As $k$ increases at moderate $T$, our simple verification method outperforms the optimal with-replacement method from SpecTr.

\subsection{\sysname{} calibrated dynamic draft tree}
\label{section:Gumbo Calibrated Dynamic Draft Tree}

Empirical testing shows that in most settings, our new method of sampling and verifying draft tokens increases the average acceptance length over EAGLE-3 \cite{eagle3}, but the gain is limited by how we expand and rerank tokens in our dynamic draft tree.
This is because the dynamic draft tree's expansion and reranking, which ultimately determine whether a token is verified, depend on how we estimate the global acceptance rate $V_i$ of each token $x_{i}$ in the draft tree, which measures whether it is worthwhile keeping $x_{i}$ for the verification phase. 

The global acceptance rate $V_i$ is defined to be $\P(x_{i}\text{ is accepted})$ while local acceptance rate is defined to be $\P(x_{i}\text{ is accepted} | \text{Parent}(x_{i}) \text{ is accepted})$. Global acceptance rate can be computed using the product sum of the local acceptance rates. In EAGLE-3 \cite{eagle3}, the local acceptance rate is simply $p(x_{i} | \text{Parent}(x_{i}))$ and thus the draft probability $q(x_{i}|\text{Parent}(x_{i}))$ would be a meaningful plug-in estimate. 

The issue is that 
it is not an accurate predictor 
for \sysname{}. For example, when switching over from greedy drafting to \sysname{} drafting and verification running LLaMA-Instruct 3.1 8B \cite{grattafiori2024llama3herdmodels} on the MT-Bench \cite{zheng2023judgingllmasajudgemtbenchchatbot} dataset, we observe that the AUC-ROC score for predicting acceptance using draft-probabilities drops from 0.8964 to 0.8395.

Beyond greedy drafting, the local acceptance rate is more complicated. It is $\P(y = x_{i} | x_{1:k},\text{Parent}(x_{i}) )$ where $x_{i}$ is one of the tokens in the realized drafts $x_{1:k}$. The conditioning on $x_{1:k}$ cannot be dropped as in the greedy case. This suggests conditioning on the realized Gumbel noises $G_w$. To avoid collapsing to argmax, we propose taking an adjusted round of softmax with the observed Gumbel noise added to the logits. The softmax of logits and Gumbel noise is a reasonably accurate predictor of the (local) token acceptance for \sysname{}, with an AUC-ROC score of 0.8795 for \sysname{}.



This brings us to our new global acceptance rate estimator
$$\hat{V}_i = \prod_{x_{j}\in Path(root, x_{i})} \text{softmax}(\log q_{j, T=1.0}(u)+G_{j, u}T)(x_{j})$$
Using softmax Gumbel-scores for our dynamic draft tree results in significantly fewer rejections due to the dynamic draft tree pruning tokens that would otherwise be accepted or failing to expand tokens that are accepted. Ablation (Appendix \ref{Ablations: Attribution of the Empirical Gains}) shows that the amount of additional acceptance length our new global acceptance rate estimator provides depends on temperature. This new global acceptance rate estimator dominates the aggregate improvement at $T=1$, whereas shared-Gumbel sampling and its interaction with calibration dominate at $T=1.5$.





\section{Experiments}
\label{section:Experiments}

\begin{table*}[t]
\caption{Speedup over autoregressive decoding and average acceptance length $\tau$ across datasets, models, and temperatures.}
\label{table: big table}
\centering
\scriptsize
\setlength{\tabcolsep}{4pt}
\renewcommand{\arraystretch}{1.08}
\resizebox{\textwidth}{!}{%
\begin{tabular}{@{}llcccccccccccc@{}}
\toprule
& & \multicolumn{2}{c}{MT-bench} & \multicolumn{2}{c}{HumanEval} & \multicolumn{2}{c}{GSM8K} & \multicolumn{2}{c}{Alpaca} & \multicolumn{2}{c}{CNN/DM} & \multicolumn{2}{c}{Mean} \\
\cmidrule(lr){3-4} \cmidrule(lr){5-6} \cmidrule(lr){7-8} \cmidrule(lr){9-10} \cmidrule(lr){11-12} \cmidrule(lr){13-14}
Model & Method & Speedup & $\tau$ & Speedup & $\tau$ & Speedup & $\tau$ & Speedup & $\tau$ & Speedup & $\tau$ & Speedup & $\tau$ \\
\midrule
\multicolumn{14}{c}{\textbf{Temperature=0.5}} \\
\midrule
\multirow{2}{*}{V 13B} & EAGLE & \textbf{4.03x} & 6.86 & 4.42x & 7.98 & \textbf{3.88x} & \textbf{6.60} & 3.89x & 6.70 & \textbf{3.90x} & 6.70 & 4.02x & 6.97 \\
 & \sysname{} & 3.93x & \textbf{6.92} & \textbf{4.67x} & \textbf{8.10} & 3.81x & 6.59 & \textbf{4.02x} & \textbf{6.89} & 3.85x & \textbf{6.74} & \textbf{4.06x} & \textbf{7.05} \\
\midrule
\multirow{2}{*}{L31 8B} & EAGLE & 3.63x & 6.09 & 4.21x & 6.98 & 3.61x & 6.29 & 3.78x & 6.67 & 3.17x & 5.27 & 3.68x & 6.26 \\
 & \sysname{} & \textbf{3.69x} & \textbf{6.18} & \textbf{4.26x} & \textbf{6.99} & \textbf{3.73x} & \textbf{6.35} & \textbf{3.98x} & \textbf{6.78} & \textbf{3.26x} & \textbf{5.33} & \textbf{3.78x} & \textbf{6.33} \\
\midrule
\multirow{2}{*}{L33 70B} & EAGLE & 4.43x & \textbf{5.88} & 5.09x & 6.87 & 4.72x & \textbf{6.37} & 5.07x & \textbf{6.53} & \textbf{3.92x} & \textbf{5.17} & 4.65x & \textbf{6.16} \\
 & \sysname{} & \textbf{4.43x} & 5.84 & \textbf{5.21x} & \textbf{6.87} & \textbf{4.72x} & 6.31 & \textbf{5.16x} & 6.50 & 3.91x & 5.10 & \textbf{4.69x} & 6.12 \\
\midrule
\multirow{2}{*}{DSL 8B} & EAGLE & 3.39x & 5.59 & \textbf{3.91x} & 6.37 & 4.43x & 7.22 & 3.06x & 5.30 & \textbf{3.06x} & 4.90 & 3.57x & 5.88 \\
 & \sysname{} & \textbf{3.44x} & \textbf{5.72} & 3.89x & \textbf{6.55} & \textbf{4.53x} & \textbf{7.32} & \textbf{3.22x} & \textbf{5.42} & 3.02x & \textbf{4.93} & \textbf{3.62x} & \textbf{5.99} \\
\midrule
\multicolumn{14}{c}{\textbf{Temperature=1.0}} \\
\midrule
\multirow{2}{*}{V 13B} & EAGLE & 3.52x & 5.71 & 3.84x & 6.45 & \textbf{3.46x} & \textbf{5.90} & 3.11x & 5.40 & \textbf{3.36x} & 5.95 & 3.46x & 5.89 \\
 & \sysname{} & \textbf{3.57x} & \textbf{6.00} & \textbf{3.97x} & \textbf{6.85} & 3.41x & 5.90 & \textbf{3.48x} & \textbf{6.11} & 3.34x & \textbf{6.00} & \textbf{3.55x} & \textbf{6.17} \\
\midrule
\multirow{2}{*}{L31 8B} & EAGLE & 2.47x & 4.10 & 3.72x & 6.13 & 2.77x & 4.63 & 3.22x & 5.43 & 2.68x & 4.43 & 2.97x & 4.94 \\
 & \sysname{} & \textbf{2.98x} & \textbf{4.99} & \textbf{3.76x} & \textbf{6.32} & \textbf{3.12x} & \textbf{5.30} & \textbf{3.52x} & \textbf{6.01} & \textbf{2.84x} & \textbf{4.74} & \textbf{3.25x} & \textbf{5.47} \\
\midrule
\multirow{2}{*}{L33 70B} & EAGLE & \textbf{4.34x} & \textbf{5.67} & \textbf{5.03x} & \textbf{6.52} & \textbf{4.54x} & \textbf{6.17} & \textbf{4.89x} & \textbf{6.37} & \textbf{3.83x} & \textbf{5.11} & \textbf{4.53x} & \textbf{5.97} \\
 & \sysname{} & 3.81x & 5.30 & 4.96x & 6.41 & 4.39x & 5.86 & 4.74x & 6.01 & 3.61x & 4.68 & 4.30x & 5.65 \\
\midrule
\multirow{2}{*}{DSL 8B} & EAGLE & 2.78x & 4.67 & 3.40x & 5.46 & 3.90x & 6.43 & 2.82x & 4.37 & 2.64x & 4.31 & 3.11x & 5.05 \\
 & \sysname{} & \textbf{2.91x} & \textbf{5.04} & \textbf{3.64x} & \textbf{5.95} & \textbf{4.08x} & \textbf{6.63} & \textbf{3.07x} & \textbf{4.84} & \textbf{2.69x} & \textbf{4.41} & \textbf{3.28x} & \textbf{5.37} \\
\midrule
\multicolumn{14}{c}{\textbf{Temperature=1.5}} \\
\midrule
\multirow{2}{*}{V 13B} & EAGLE & 0.74x & 1.18 & 0.68x & 1.13 & 0.75x & 1.29 & 0.70x & 1.20 & 0.80x & 1.39 & 0.74x & 1.24 \\
 & \sysname{} & \textbf{1.80x} & \textbf{2.89} & \textbf{1.68x} & \textbf{2.79} & \textbf{1.75x} & \textbf{2.93} & \textbf{1.64x} & \textbf{2.91} & \textbf{1.74x} & \textbf{3.06} & \textbf{1.72x} & \textbf{2.92} \\
\midrule
\multirow{2}{*}{L31 8B} & EAGLE & 0.67x & 1.08 & 0.72x & 1.19 & 0.72x & 1.16 & 0.69x & 1.12 & 0.67x & 1.09 & 0.70x & 1.13 \\
 & \sysname{} & \textbf{1.36x} & \textbf{2.21} & \textbf{1.38x} & \textbf{2.33} & \textbf{1.45x} & \textbf{2.30} & \textbf{1.40x} & \textbf{2.30} & \textbf{1.35x} & \textbf{2.18} & \textbf{1.39x} & \textbf{2.27} \\
\midrule
\multirow{2}{*}{L33 70B} & EAGLE & 2.17x & 2.85 & 2.27x & 2.96 & \textbf{4.07x} & \textbf{5.64} & \textbf{3.05x} & \textbf{4.04} & \textbf{3.23x} & \textbf{4.33} & \textbf{2.96x} & \textbf{3.97} \\
 & \sysname{} & \textbf{2.37x} & \textbf{3.07} & \textbf{2.68x} & \textbf{3.50} & 3.09x & 4.16 & 2.86x & 3.81 & 2.48x & 3.25 & 2.69x & 3.56 \\
\midrule
\multirow{2}{*}{DSL 8B} & EAGLE & 0.74x & 1.20 & 1.06x & 1.71 & 0.74x & 1.14 & 0.70x & 1.13 & 0.69x & 1.13 & 0.79x & 1.26 \\
 & \sysname{} & \textbf{1.06x} & \textbf{1.71} & \textbf{1.51x} & \textbf{2.38} & \textbf{1.07x} & \textbf{1.62} & \textbf{1.01x} & \textbf{1.60} & \textbf{0.97x} & \textbf{1.56} & \textbf{1.12x} & \textbf{1.77} \\
\bottomrule
\end{tabular}%
}
\label{tab:gumbo-speedup-acceptance}
\end{table*}

We evaluate \sysname{} on average acceptance length and speedup compared to EAGLE-3 \cite{eagle3} (Section~\ref{section:Effectiveness}) and evaluate its performance on the highly optimized, production-grade SGLang framework (Section~\ref{section:Gumbo in SGLang}).


\textbf{Models.} We conduct experiments on the open-source models with official draft models provided by EAGLE-3: Vicuna 13B (V 13B) \cite{vicuna2023}, LLaMA-Instruct 3.1 8B (L31 8B), LLaMA-Instruct 3.3 70B (L33 70B) \cite{grattafiori2024llama3herdmodels}, and DeepSeek-R1-Distill-LLaMA 8B (DSL 8B) \cite{Guo_2025}. For our draft models, we use the official EAGLE-3 models provided \cite{eagle3}.

\textbf{Tasks.} We evaluate on five tasks: multi-turn conversation, code generation, mathematical reasoning, instruction following, and summarization using the MT-bench \cite{zheng2023judgingllmasajudgemtbenchchatbot}, HumanEval \cite{chen2021evaluatinglargelanguagemodels}, GSM8K \cite{cobbe2021trainingverifierssolvemath}, Alpaca \cite{alpaca2023}, and CNN/Daily Mail \cite{nallapati-etal-2016-abstractive} datasets respectively.

\textbf{Metrics.} As proven in Section~\ref{section:Gumbo Drafting and Verification}, \sysname{} preserves the original target model distribution, ensuring no loss in performance. Instead of measuring the output quality, we thus assess acceleration performance using:
\begin{itemize}
    \item \textbf{Speedup ratio:} The speedup ratio relative to vanilla autoregressive decoding.
    \item \textbf{Average acceptance length $\tau$:} The average number of tokens generated per drafting-verification cycle.
\end{itemize}

\textbf{Comparison.} We use autoregressive decoding as the benchmark for speedup ratios (1.00x) and compare \sysname{}'s performance to the original EAGLE-3, which uses a draft tree with greedy drafting.
The precise implementation details of these methods and the measurements of variance are in Appendix A.

\subsection{Effectiveness}
\label{section:Effectiveness}

Table \ref{table: big table} compares the performance of \sysname{} and EAGLE-3 in temperatures of 0.5, 1.0, and 1.5 representing lower-temperature reference, practically motivated stochastic-decoding, and stress test settings. 
In high-temperature (temperature=1.0) settings, \sysname{} has greater acceptance length and speedup compared to EAGLE-3 across most models and datasets, with up to a +20.5\% increase in speedup and +21.7\% increase in acceptance length. The one exception is the LLaMA 3.3 70B model \cite{grattafiori2024llama3herdmodels}, where Gumbo performs slightly worse across datasets.

In lower temperature settings (temperature=0.5), \sysname{} performs marginally better than EAGLE-3 in the majority of settings, but the difference is small, with $ \leq 0.10\text{x}$ per-model mean differences in speedup in all models. However, in very high-temperature settings (temperature=1.5), \sysname{} shows a substantial performance improvement over EAGLE-3 in all models except LLaMA 3.3 70B \cite{grattafiori2024llama3herdmodels}. \sysname{} notably achieves speedup over vanilla autoregressive decoding in multiple settings where EAGLE-3's speedup is $< 1.00\text{x}$.

\subsection{\sysname{} in SGLang}
\label{section:Gumbo in SGLang}

\begin{figure}
  \centering
  \includegraphics[width=\columnwidth]{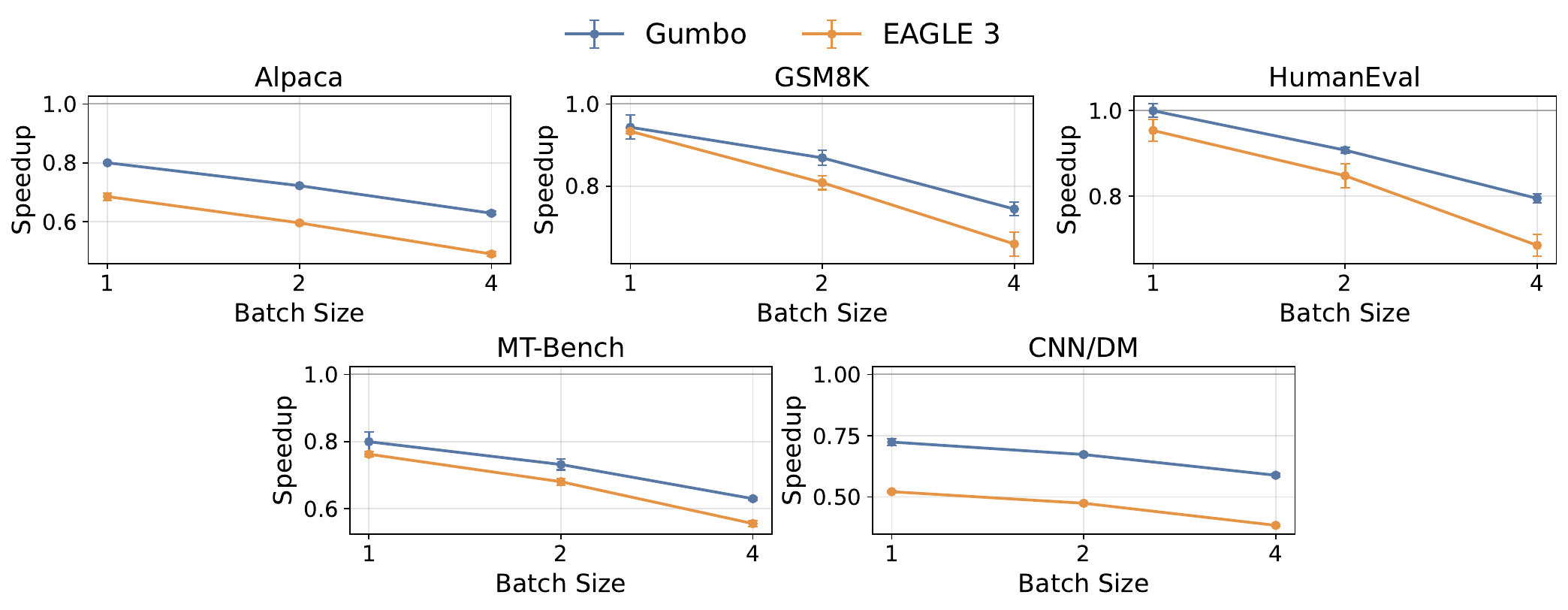}
  \caption{Comparison between \sysname{}'s and EAGLE-3's SGLang speedup for LLaMA-Instruct 3.1 8B across datasets and batch sizes. \sysname{} consistently offers greater speedup, but neither is faster than the autoregressive baseline because of tree-attention overhead. }
  \label{fig:sglang}
\end{figure}

We also evaluate \sysname{} on SGLang with CUDA optimizations. The major additional memory requirement of \sysname{} is its Gumbel noise. Thus, we allocate a Gumbel noise buffer based on the maximum batch size, the number of layers of speculative decoding, and the vocabulary size. This buffer is allocated once at engine startup as a single tensor and reused across every speculative iteration. We use other CUDA optimizations from EAGLE-3 \cite{eagle3}.

We test the LLaMA 3.1 model \cite{grattafiori2024llama3herdmodels} at temperature 1.0 for speedup across the five datasets and batch sizes 1, 2, and 4. As shown in Figure~\ref{fig:sglang}, the \sysname{} enables consistently greater speedup than EAGLE-3.

\section{Limitations and future work}  

In this section, we discuss some of the limitations of \sysname{} and directions for future work.


\textbf{Limitations.} Greedy drafting can outperform \sysname{} on sharp, poorly aligned targets, such as LLaMa-Instruct 3.3 70B at $T=1.0$ (Appendix~\ref{Ablations: Underperformance on LLaMA 3.3 70B}). \sysname{}'s speedup drops at higher temperature as draft-target mismatch grows (Appendix~\ref{Ablations: Degradation in High-Temperature}). SGLang tree-attention overhead makes \sysname{} slower than autoregressive decoding. This downside can be limited with a throughput gate (Appendix~\ref{Ablations: SGLang Throughput Gate}). \sysname{}'s full-vocabulary Gumbel buffer adds modest overhead (Appendix~\ref{Ablations: Runtime and Memory Breakdown}).



\textbf{Sampling and expanding draft tree without the Gumbel-max trick.} With our drafter-invariant verification algorithm, we are not restricted to using the Gumbel score when choosing draft tokens. Our preliminary experiments suggest that a calibrated equation using the draft logit and Gumbel noise meaningfully improves upon \sysname{}, especially when \sysname{} underperforms greedy drafting.

\section{Conclusion}

We explore the limitations of modern speculative decoding in high-temperature settings and introduce \sysname{}, a new speculative sampler designed to increase speedup and the average acceptance length of high-temperature speculative decoding. We prove that \sysname{} enables sampling draft tokens with temperature in a dynamic draft tree, verification without requiring draft token probabilities, and better acceptance rate prediction when sampling draft tokens with temperature. \sysname{} applied to EAGLE-3 substantially increases its average acceptance length and speedup without requiring additional training.

\begin{ack}
This work is partially supported by a gift by Google and gifts by Together AI and AMD under the FAR Research Grant.
JY is partially supported by the National Science Foundation Graduate Research Fellowship Program under Grant No. DGE- 2545911. We thank Hayden Prairie and Sunil Madhow for the brainstorming sessions and Ziteng Sun for early discussions of Gumbel sampling for speculative decoding. 
\end{ack}

\newpage
\gumboRestoreSpacing

{

\bibliographystyle{abbrvnat}
\bibliography{refs}

}


\appendix

\section{Experiment Details}

\subsection{Implementation Details}

\textbf{Hardware:} All experiments were run on 8x B200 GPUs unless overwise specified. SGLang experiments were run on 8x H200 GPUs. One process was run per GPU, with the exception of LLaMA-Instruct 3.3 70B processes which ran on 4 GPUs.

\textbf{Figure~\ref{fig:greedy vs temp}:} In both experiments, we use LLaMA-Instruct 3.1 8B \cite{grattafiori2024llama3herdmodels} as our target model and measure the acceptance rate of greedy drafting and \sysname{} with a draft chain of length 3 across different settings. For the first experiment we use the same LLaMA model for drafting, and for the second experiment we set the temperature to 1.0 and change the draft distributions to be a set TV distance away from the target distributions. Speedup is the ratio of pooled throughput, total generated tokens over total wall time across all seeds and questions, to that of autoregressive decoding pooled over its seeds; $\tau$ is the mean over seeds.

\textbf{Table~\ref{tab:gumbo-complexity}:} The Vicuna-13B \cite{vicuna2023} ($|\mathcal{V}| = 32000$) model was run with 2 child nodes ($k=2$), and the time it took to draft the first draft token, and derive the resampled distribution for "Temp. drafting w/ resampling", was measured.

\textbf{Table~\ref{table: big table}:} EAGLE-3 (Apache-2.0) \cite{eagle3} and \sysname{} were compared using the same parameters: 60 draft tokens verified, 10 child nodes ($k=10$), depth of 8, and 512 max tokens for generation. 16 runs were recorded and the average is displayed on the table.

\textbf{Figure~\ref{fig:sglang}:} EAGLE-3 \cite{eagle3} and \sysname{} were compared using the same parameters: temperature of 1.0, 60 draft tokens verified, 10 child nodes, depth of 5, and 512 max tokens for generation.

\subsection{Broader Impact}
\sysname{} accelerates the performance of LLMs in high temperature settings. The potential positive and negative social impacts LLMs already have, such as both increased productivity and increased misinformation, could be amplified with the deployment of this method.

\subsection{Full Table}

\begin{table*}[t]
\caption{Speedup over autoregressive decoding and average acceptance length $\tau$ on MT-bench, HumanEval, and GSM8K across models and temperatures. Speedup is the ratio of pooled throughput, total generated tokens over total wall time across all seeds and questions, to that of autoregressive decoding pooled over its seeds; its $\pm$ is the standard deviation across seeds of the per-seed throughput ratio. $\tau$ is the mean $\pm$ standard deviation across seeds.  (Part 1 of 2; the remaining datasets and the overall mean are reported in Table~\ref{tab:gumbo-speedup-acceptance-meanstd-part2}.)}
\label{table: big table meanstd part1}
\centering
\scriptsize
\setlength{\tabcolsep}{4pt}
\renewcommand{\arraystretch}{1.08}
\resizebox{\textwidth}{!}{%
\begin{tabular}{@{}llcccccc@{}}
\toprule
& & \multicolumn{2}{c}{MT-bench} & \multicolumn{2}{c}{HumanEval} & \multicolumn{2}{c}{GSM8K} \\
\cmidrule(lr){3-4} \cmidrule(lr){5-6} \cmidrule(lr){7-8}
Model & Method & Speedup & $\tau$ & Speedup & $\tau$ & Speedup & $\tau$ \\
\midrule
\multicolumn{8}{c}{\textbf{Temperature=0.5}} \\
\midrule
\multirow{2}{*}{V 13B} & EAGLE & \textbf{$4.0305 {\pm} 0.0384$} & $6.8577 {\pm} 0.0672$ & $4.4155 {\pm} 0.1001$ & $7.9806 {\pm} 0.1844$ & \textbf{$3.8790 {\pm} 0.0446$} & \textbf{$6.5963 {\pm} 0.0771$} \\
 & \sysname{} & $3.9290 {\pm} 0.0484$ & \textbf{$6.9206 {\pm} 0.0891$} & \textbf{$4.6729 {\pm} 0.0389$} & \textbf{$8.0954 {\pm} 0.0704$} & $3.8110 {\pm} 0.0379$ & $6.5919 {\pm} 0.0726$ \\
\midrule
\multirow{2}{*}{L31 8B} & EAGLE & $3.6302 {\pm} 0.0246$ & $6.0949 {\pm} 0.0411$ & $4.2132 {\pm} 0.0374$ & $6.9814 {\pm} 0.0645$ & $3.6054 {\pm} 0.0243$ & $6.2856 {\pm} 0.0443$ \\
 & \sysname{} & \textbf{$3.6898 {\pm} 0.0195$} & \textbf{$6.1836 {\pm} 0.0349$} & \textbf{$4.2573 {\pm} 0.0294$} & \textbf{$6.9916 {\pm} 0.0506$} & \textbf{$3.7338 {\pm} 0.0367$} & \textbf{$6.3460 {\pm} 0.0633$} \\
\midrule
\multirow{2}{*}{L33 70B} & EAGLE & $4.4275 {\pm} 0.0317$ & \textbf{$5.8803 {\pm} 0.0423$} & $5.0885 {\pm} 0.0424$ & $6.8656 {\pm} 0.0580$ & $4.7206 {\pm} 0.0461$ & \textbf{$6.3683 {\pm} 0.0656$} \\
 & \sysname{} & \textbf{$4.4284 {\pm} 0.0270$} & $5.8403 {\pm} 0.0347$ & \textbf{$5.2107 {\pm} 0.0390$} & \textbf{$6.8700 {\pm} 0.0529$} & \textbf{$4.7239 {\pm} 0.0458$} & $6.3072 {\pm} 0.0643$ \\
\midrule
\multirow{2}{*}{DSL 8B} & EAGLE & $3.3905 {\pm} 0.0344$ & $5.5884 {\pm} 0.0582$ & \textbf{$3.9101 {\pm} 0.0253$} & $6.3718 {\pm} 0.0406$ & $4.4308 {\pm} 0.0588$ & $7.2224 {\pm} 0.0990$ \\
 & \sysname{} & \textbf{$3.4425 {\pm} 0.0182$} & \textbf{$5.7172 {\pm} 0.0317$} & $3.8866 {\pm} 0.0228$ & \textbf{$6.5467 {\pm} 0.0398$} & \textbf{$4.5282 {\pm} 0.0408$} & \textbf{$7.3175 {\pm} 0.0676$} \\
\midrule
\multicolumn{8}{c}{\textbf{Temperature=1.0}} \\
\midrule
\multirow{2}{*}{V 13B} & EAGLE & $3.5186 {\pm} 0.0609$ & $5.7148 {\pm} 0.1012$ & $3.8428 {\pm} 0.2385$ & $6.4542 {\pm} 0.3959$ & \textbf{$3.4626 {\pm} 0.0830$} & \textbf{$5.9050 {\pm} 0.1416$} \\
 & \sysname{} & \textbf{$3.5711 {\pm} 0.0421$} & \textbf{$6.0033 {\pm} 0.0742$} & \textbf{$3.9661 {\pm} 0.0619$} & \textbf{$6.8537 {\pm} 0.1092$} & $3.4064 {\pm} 0.0411$ & $5.8996 {\pm} 0.0756$ \\
\midrule
\multirow{2}{*}{L31 8B} & EAGLE & $2.4729 {\pm} 0.0841$ & $4.0994 {\pm} 0.1409$ & $3.7235 {\pm} 0.0594$ & $6.1308 {\pm} 0.0989$ & $2.7683 {\pm} 0.2035$ & $4.6281 {\pm} 0.3458$ \\
 & \sysname{} & \textbf{$2.9810 {\pm} 0.0362$} & \textbf{$4.9898 {\pm} 0.0634$} & \textbf{$3.7641 {\pm} 0.0593$} & \textbf{$6.3159 {\pm} 0.1029$} & \textbf{$3.1240 {\pm} 0.0575$} & \textbf{$5.3036 {\pm} 0.1026$} \\
\midrule
\multirow{2}{*}{L33 70B} & EAGLE & \textbf{$4.3402 {\pm} 0.0347$} & \textbf{$5.6738 {\pm} 0.0467$} & \textbf{$5.0304 {\pm} 0.0466$} & \textbf{$6.5168 {\pm} 0.0614$} & \textbf{$4.5440 {\pm} 0.0395$} & \textbf{$6.1715 {\pm} 0.0549$} \\
 & \sysname{} & $3.8126 {\pm} 0.0318$ & $5.2981 {\pm} 0.0453$ & $4.9641 {\pm} 0.0356$ & $6.4119 {\pm} 0.0474$ & $4.3916 {\pm} 0.0448$ & $5.8596 {\pm} 0.0637$ \\
\midrule
\multirow{2}{*}{DSL 8B} & EAGLE & $2.7758 {\pm} 0.0371$ & $4.6723 {\pm} 0.0637$ & $3.3954 {\pm} 0.0303$ & $5.4575 {\pm} 0.0489$ & $3.8973 {\pm} 0.1631$ & $6.4329 {\pm} 0.2758$ \\
 & \sysname{} & \textbf{$2.9076 {\pm} 0.0447$} & \textbf{$5.0397 {\pm} 0.0800$} & \textbf{$3.6406 {\pm} 0.0237$} & \textbf{$5.9459 {\pm} 0.0402$} & \textbf{$4.0761 {\pm} 0.0311$} & \textbf{$6.6289 {\pm} 0.0530$} \\
\midrule
\multicolumn{8}{c}{\textbf{Temperature=1.5}} \\
\midrule
\multirow{2}{*}{V 13B} & EAGLE & $0.7393 {\pm} 0.0177$ & $1.1752 {\pm} 0.0282$ & $0.6816 {\pm} 0.0271$ & $1.1318 {\pm} 0.0441$ & $0.7487 {\pm} 0.0375$ & $1.2925 {\pm} 0.0646$ \\
 & \sysname{} & \textbf{$1.8008 {\pm} 0.0135$} & \textbf{$2.8929 {\pm} 0.0223$} & \textbf{$1.6755 {\pm} 0.0193$} & \textbf{$2.7883 {\pm} 0.0329$} & \textbf{$1.7467 {\pm} 0.0263$} & \textbf{$2.9322 {\pm} 0.0460$} \\
\midrule
\multirow{2}{*}{L31 8B} & EAGLE & $0.6678 {\pm} 0.0043$ & $1.0783 {\pm} 0.0069$ & $0.7240 {\pm} 0.0260$ & $1.1876 {\pm} 0.0428$ & $0.7213 {\pm} 0.0120$ & $1.1572 {\pm} 0.0193$ \\
 & \sysname{} & \textbf{$1.3572 {\pm} 0.0089$} & \textbf{$2.2134 {\pm} 0.0147$} & \textbf{$1.3828 {\pm} 0.0124$} & \textbf{$2.3289 {\pm} 0.0212$} & \textbf{$1.4469 {\pm} 0.0098$} & \textbf{$2.3018 {\pm} 0.0160$} \\
\midrule
\multirow{2}{*}{L33 70B} & EAGLE & $2.1677 {\pm} 0.1190$ & $2.8491 {\pm} 0.1576$ & $2.2712 {\pm} 0.1903$ & $2.9615 {\pm} 0.2482$ & \textbf{$4.0682 {\pm} 0.2214$} & \textbf{$5.6440 {\pm} 0.3198$} \\
 & \sysname{} & \textbf{$2.3661 {\pm} 0.0646$} & \textbf{$3.0733 {\pm} 0.0849$} & \textbf{$2.6793 {\pm} 0.0916$} & \textbf{$3.5015 {\pm} 0.1219$} & $3.0877 {\pm} 0.0800$ & $4.1622 {\pm} 0.1134$ \\
\midrule
\multirow{2}{*}{DSL 8B} & EAGLE & $0.7389 {\pm} 0.0269$ & $1.2049 {\pm} 0.0437$ & $1.0615 {\pm} 0.0813$ & $1.7126 {\pm} 0.1307$ & $0.7357 {\pm} 0.0271$ & $1.1433 {\pm} 0.0419$ \\
 & \sysname{} & \textbf{$1.0635 {\pm} 0.0175$} & \textbf{$1.7064 {\pm} 0.0285$} & \textbf{$1.5091 {\pm} 0.0374$} & \textbf{$2.3822 {\pm} 0.0600$} & \textbf{$1.0662 {\pm} 0.0145$} & \textbf{$1.6234 {\pm} 0.0222$} \\
\bottomrule
\end{tabular}%
}
\label{tab:gumbo-speedup-acceptance-meanstd-part1}
\end{table*}

\begin{table*}[t]
\caption{Speedup over autoregressive decoding and average acceptance length $\tau$ on Alpaca and CNN/DM across models and temperatures, together with the overall mean across all five datasets. Speedup is the ratio of pooled throughput, total generated tokens over total wall time across all seeds and questions, to that of autoregressive decoding pooled over its seeds; its $\pm$ is the standard deviation across seeds of the per-seed throughput ratio. $\tau$ is the mean $\pm$ standard deviation across seeds. The ``Mean'' column averages the per-dataset values and reports the RMS of the per-dataset standard deviations.  (Part 2 of 2; see Table~\ref{tab:gumbo-speedup-acceptance-meanstd-part1} for the remaining datasets.)}
\label{table: big table meanstd part2}
\centering
\scriptsize
\setlength{\tabcolsep}{4pt}
\renewcommand{\arraystretch}{1.08}
\resizebox{\textwidth}{!}{%
\begin{tabular}{@{}llcccccc@{}}
\toprule
& & \multicolumn{2}{c}{Alpaca} & \multicolumn{2}{c}{CNN/DM} & \multicolumn{2}{c}{Mean} \\
\cmidrule(lr){3-4} \cmidrule(lr){5-6} \cmidrule(lr){7-8}
Model & Method & Speedup & $\tau$ & Speedup & $\tau$ & Speedup & $\tau$ \\
\midrule
\multicolumn{8}{c}{\textbf{Temperature=0.5}} \\
\midrule
\multirow{2}{*}{V 13B} & EAGLE & $3.8888 {\pm} 0.0561$ & $6.6979 {\pm} 0.0994$ & \textbf{$3.9028 {\pm} 0.0431$} & $6.7001 {\pm} 0.0701$ & $4.0233 {\pm} 0.0608$ & $6.9665 {\pm} 0.1089$ \\
 & \sysname{} & \textbf{$4.0175 {\pm} 0.0535$} & \textbf{$6.8867 {\pm} 0.0922$} & $3.8487 {\pm} 0.0488$ & \textbf{$6.7389 {\pm} 0.0922$} & \textbf{$4.0558 {\pm} 0.0459$} & \textbf{$7.0467 {\pm} 0.0839$} \\
\midrule
\multirow{2}{*}{L31 8B} & EAGLE & $3.7799 {\pm} 0.0438$ & $6.6719 {\pm} 0.0811$ & $3.1726 {\pm} 0.0194$ & $5.2706 {\pm} 0.0348$ & $3.6802 {\pm} 0.0313$ & $6.2609 {\pm} 0.0559$ \\
 & \sysname{} & \textbf{$3.9831 {\pm} 0.0334$} & \textbf{$6.7792 {\pm} 0.0585$} & \textbf{$3.2577 {\pm} 0.0198$} & \textbf{$5.3335 {\pm} 0.0333$} & \textbf{$3.7844 {\pm} 0.0286$} & \textbf{$6.3268 {\pm} 0.0496$} \\
\midrule
\multirow{2}{*}{L33 70B} & EAGLE & $5.0703 {\pm} 0.0390$ & \textbf{$6.5347 {\pm} 0.0537$} & \textbf{$3.9213 {\pm} 0.0269$} & \textbf{$5.1726 {\pm} 0.0354$} & $4.6456 {\pm} 0.0379$ & \textbf{$6.1643 {\pm} 0.0521$} \\
 & \sysname{} & \textbf{$5.1626 {\pm} 0.0538$} & $6.5018 {\pm} 0.0692$ & $3.9096 {\pm} 0.0212$ & $5.1005 {\pm} 0.0277$ & \textbf{$4.6871 {\pm} 0.0392$} & $6.1239 {\pm} 0.0524$ \\
\midrule
\multirow{2}{*}{DSL 8B} & EAGLE & $3.0550 {\pm} 0.0299$ & $5.2998 {\pm} 0.0528$ & \textbf{$3.0551 {\pm} 0.0190$} & $4.8963 {\pm} 0.0280$ & $3.5683 {\pm} 0.0361$ & $5.8757 {\pm} 0.0607$ \\
 & \sysname{} & \textbf{$3.2211 {\pm} 0.0235$} & \textbf{$5.4159 {\pm} 0.0415$} & $3.0163 {\pm} 0.0170$ & \textbf{$4.9312 {\pm} 0.0296$} & \textbf{$3.6189 {\pm} 0.0259$} & \textbf{$5.9857 {\pm} 0.0442$} \\
\midrule
\multicolumn{8}{c}{\textbf{Temperature=1.0}} \\
\midrule
\multirow{2}{*}{V 13B} & EAGLE & $3.1084 {\pm} 0.1498$ & $5.4025 {\pm} 0.2675$ & \textbf{$3.3592 {\pm} 0.0535$} & $5.9513 {\pm} 0.1035$ & $3.4583 {\pm} 0.1362$ & $5.8855 {\pm} 0.2321$ \\
 & \sysname{} & \textbf{$3.4760 {\pm} 0.1044$} & \textbf{$6.1079 {\pm} 0.1969$} & $3.3443 {\pm} 0.0369$ & \textbf{$6.0049 {\pm} 0.0705$} & \textbf{$3.5528 {\pm} 0.0625$} & \textbf{$6.1739 {\pm} 0.1157$} \\
\midrule
\multirow{2}{*}{L31 8B} & EAGLE & $3.2180 {\pm} 0.1282$ & $5.4259 {\pm} 0.2202$ & $2.6755 {\pm} 0.0513$ & $4.4298 {\pm} 0.0865$ & $2.9716 {\pm} 0.1193$ & $4.9428 {\pm} 0.2026$ \\
 & \sysname{} & \textbf{$3.5214 {\pm} 0.0906$} & \textbf{$6.0139 {\pm} 0.1630$} & \textbf{$2.8386 {\pm} 0.0295$} & \textbf{$4.7360 {\pm} 0.0485$} & \textbf{$3.2458 {\pm} 0.0587$} & \textbf{$5.4719 {\pm} 0.1040$} \\
\midrule
\multirow{2}{*}{L33 70B} & EAGLE & \textbf{$4.8904 {\pm} 0.0639$} & \textbf{$6.3703 {\pm} 0.0862$} & \textbf{$3.8296 {\pm} 0.0278$} & \textbf{$5.1077 {\pm} 0.0377$} & \textbf{$4.5269 {\pm} 0.0443$} & \textbf{$5.9680 {\pm} 0.0597$} \\
 & \sysname{} & $4.7361 {\pm} 0.0461$ & $6.0058 {\pm} 0.0596$ & $3.6080 {\pm} 0.0211$ & $4.6769 {\pm} 0.0295$ & $4.3025 {\pm} 0.0370$ & $5.6505 {\pm} 0.0506$ \\
\midrule
\multirow{2}{*}{DSL 8B} & EAGLE & $2.8178 {\pm} 0.0518$ & $4.3733 {\pm} 0.0813$ & $2.6398 {\pm} 0.0361$ & $4.3116 {\pm} 0.0575$ & $3.1052 {\pm} 0.0811$ & $5.0495 {\pm} 0.1359$ \\
 & \sysname{} & \textbf{$3.0668 {\pm} 0.0558$} & \textbf{$4.8428 {\pm} 0.0915$} & \textbf{$2.6922 {\pm} 0.0282$} & \textbf{$4.4136 {\pm} 0.0488$} & \textbf{$3.2767 {\pm} 0.0386$} & \textbf{$5.3742 {\pm} 0.0657$} \\
\midrule
\multicolumn{8}{c}{\textbf{Temperature=1.5}} \\
\midrule
\multirow{2}{*}{V 13B} & EAGLE & $0.7049 {\pm} 0.0291$ & $1.2013 {\pm} 0.0496$ & $0.8043 {\pm} 0.0753$ & $1.3882 {\pm} 0.1345$ & $0.7358 {\pm} 0.0423$ & $1.2378 {\pm} 0.0741$ \\
 & \sysname{} & \textbf{$1.6445 {\pm} 0.0236$} & \textbf{$2.9099 {\pm} 0.0431$} & \textbf{$1.7405 {\pm} 0.0369$} & \textbf{$3.0606 {\pm} 0.0710$} & \textbf{$1.7216 {\pm} 0.0252$} & \textbf{$2.9168 {\pm} 0.0461$} \\
\midrule
\multirow{2}{*}{L31 8B} & EAGLE & $0.6921 {\pm} 0.0136$ & $1.1248 {\pm} 0.0222$ & $0.6700 {\pm} 0.0089$ & $1.0861 {\pm} 0.0146$ & $0.6950 {\pm} 0.0149$ & $1.1268 {\pm} 0.0243$ \\
 & \sysname{} & \textbf{$1.4033 {\pm} 0.0141$} & \textbf{$2.3000 {\pm} 0.0235$} & \textbf{$1.3463 {\pm} 0.0070$} & \textbf{$2.1830 {\pm} 0.0112$} & \textbf{$1.3873 {\pm} 0.0107$} & \textbf{$2.2654 {\pm} 0.0179$} \\
\midrule
\multirow{2}{*}{L33 70B} & EAGLE & \textbf{$3.0519 {\pm} 0.3118$} & \textbf{$4.0416 {\pm} 0.4175$} & \textbf{$3.2275 {\pm} 0.2211$} & \textbf{$4.3294 {\pm} 0.3068$} & \textbf{$2.9573 {\pm} 0.2216$} & \textbf{$3.9651 {\pm} 0.3024$} \\
 & \sysname{} & $2.8629 {\pm} 0.1249$ & $3.8143 {\pm} 0.1708$ & $2.4782 {\pm} 0.0319$ & $3.2498 {\pm} 0.0432$ & $2.6948 {\pm} 0.0844$ & $3.5602 {\pm} 0.1148$ \\
\midrule
\multirow{2}{*}{DSL 8B} & EAGLE & $0.7015 {\pm} 0.0150$ & $1.1338 {\pm} 0.0240$ & $0.6909 {\pm} 0.0136$ & $1.1274 {\pm} 0.0221$ & $0.7857 {\pm} 0.0412$ & $1.2644 {\pm} 0.0660$ \\
 & \sysname{} & \textbf{$1.0063 {\pm} 0.0083$} & \textbf{$1.6037 {\pm} 0.0137$} & \textbf{$0.9671 {\pm} 0.0109$} & \textbf{$1.5574 {\pm} 0.0177$} & \textbf{$1.1225 {\pm} 0.0205$} & \textbf{$1.7746 {\pm} 0.0329$} \\
\bottomrule
\end{tabular}%
}
\label{tab:gumbo-speedup-acceptance-meanstd-part2}
\end{table*}

\pagebreak
\section{Theoretical Analysis of Multi-draft Gumbel-Speculative Decoding}\label{sec:gumboK}
In this section, we develop the theory for Gumbo. 

The result for $K=1$ i.e., single draft was fully developed by \citet{daliri2025couplingcommunicationdrafterinvariantspeculative}. A natural question to ask is whether their results for the Gumbel speculative decoding method can be generalized to the multi-draft version. Specifically, what is the acceptance probability when $K>1$? Is it efficiently computable?   How does the performance of the multi-draft Gumbo compare to the optimal coupling under sampling without replacement?    Lastly, how does our method compare to the optimal coupling for the multi-draft SpecTr \citep{sun2023spectr} (which corresponds to multi-draft generated through sampling \emph{with replacement})? 

We provide thorough answers to these questions in the remainder of this section.
 
\subsection{Problem Setup}

Let $\Omega=\{1,\ldots,n\}$ be finite. Throughout this note, $p=(p_i)_{i=1}^n$ denotes the \emph{target} distribution and $q=(q_i)_{i=1}^n$ denotes the \emph{draft} distribution, both with full support. Let $G_i$ be iid standard Gumbel random variables. The shared-Gumbel construction draws
\[
    S_K = \TopK_i\{\log q_i+G_i\},
    \qquad
    Y = \argmax_i\{\log p_i+G_i\},
\]
where $S_K$ is the unordered set of the $K$ largest draft scores. The acceptance event is
\[
    \{Y\in S_K\}.
\]

The law of the ordered draft list generated by the Gumbel Top-$K$ construction is the Plackett--Luce law: for a sequence $(i_1,\ldots,i_K)$ of distinct items,
\[
    \Pp\{I_1=i_1,\ldots,I_K=i_K\}
    =
    \prod_{r=1}^K
    \frac{q_{i_r}}{1-\sum_{s<r}q_{i_s}}.
\]
This is the standard sampling-without-replacement distribution induced by sequential choices proportional to the remaining weights. The model is usually attributed to Luce's choice axiom and Plackett's distribution over permutations; see \cite{luce1959individual,plackett1975analysis}.

\subsection{Exact acceptance probability}

The main calculation is easiest after converting Gumbels to exponential races. Let $E_i\stackrel{\mathrm{iid}}{\sim}\mathrm{Exp}(1)$. Since $G_i\overset{d}{=}-\log E_i$,
\[
    \log q_i+G_i = -\log(E_i/q_i),
    \qquad
    \log p_i+G_i = -\log(E_i/p_i).
\]
Therefore
\[
    S_K = \text{the }K\text{ smallest items according to }E_i/q_i,
    \qquad
    Y = \argmin_i E_i/p_i.
\]

For distinct $i,j$, define
\[
    \alpha_{ij}=\frac{p_j}{p_i},
    \qquad
    \beta_{ij}=\frac{q_j}{q_i},
\]
and define the set of items that can precede $i$ in the draft ranking conditional on $Y=i$:
\[
    H_i
    =
    \left\{j\neq i:\frac{q_j}{p_j}>\frac{q_i}{p_i}\right\}
    =
    \left\{j\neq i:\beta_{ij}>\alpha_{ij}\right\}.
\]

\begin{theorem}[Exact shared-Gumbel Top-$K$ acceptance probability]
\label{thm:exact-acceptance}
For the shared-Gumbel coupling above,
\begin{align}
    A_K(p,q)
    &:=\Pp\{Y\in S_K\} \notag\\
    &=
    \sum_{i=1}^n
    \int_0^\infty
    e^{-t}
    \left[
    \sum_{\substack{A\subseteq H_i\\ |A|\le K-1}}
    \prod_{j\in A}
    \left(e^{-\alpha_{ij}t}-e^{-\beta_{ij}t}\right)
    \prod_{j\in H_i\setminus A}e^{-\beta_{ij}t}
    \prod_{\substack{j\notin H_i\\ j\neq i}}e^{-\alpha_{ij}t}
    \right]dt.
    \label{eq:exact-integral}
\end{align}
Equivalently,
\begin{align}
    A_K(p,q)
    =
    \sum_{i=1}^n
    \int_0^\infty
    e^{-t}
    [z^{\le K-1}]
    \left\{
    \prod_{j\in H_i}
    \left[e^{-\beta_{ij}t}
    +z\left(e^{-\alpha_{ij}t}-e^{-\beta_{ij}t}\right)\right]
    \prod_{\substack{j\notin H_i\\ j\neq i}}e^{-\alpha_{ij}t}
    \right\}dt,
    \label{eq:exact-generating}
\end{align}
where $[z^{\le K-1}]$ denotes the sum of coefficients of $z^0,\ldots,z^{K-1}$.
\end{theorem}

\begin{proof}
Fix $i$ and condition on $E_i=t$. The event $Y=i$ is equivalent to
\[
    \frac{E_i}{p_i}<\frac{E_j}{p_j}
    \quad\text{for all }j\neq i,
\]
or
\[
    E_j>\frac{p_j}{p_i}t=\alpha_{ij}t
    \quad\text{for all }j\neq i.
\]
Item $j$ precedes $i$ in the draft ranking exactly when
\[
    \frac{E_j}{q_j}<\frac{E_i}{q_i},
\]
or
\[
    E_j<\frac{q_j}{q_i}t=\beta_{ij}t.
\]
Thus, under the constraint $Y=i$, item $j$ can precede $i$ only if
\[
    \alpha_{ij}t<E_j<\beta_{ij}t,
\]
which is possible exactly when $\beta_{ij}>\alpha_{ij}$, i.e. $j\in H_i$.

For $j\in H_i$, the probability that $j$ precedes $i$ while remaining consistent with $Y=i$ is
\[
    \Pp\{\alpha_{ij}t<E_j<\beta_{ij}t\}
    =e^{-\alpha_{ij}t}-e^{-\beta_{ij}t}.
\]
The probability that $j\in H_i$ does not precede $i$ while remaining consistent with $Y=i$ is
\[
    \Pp\{E_j>\beta_{ij}t\}=e^{-\beta_{ij}t}.
\]
For $j\notin H_i$, item $j$ cannot precede $i$ conditional on $Y=i$, and its contribution is simply
\[
    \Pp\{E_j>\alpha_{ij}t\}=e^{-\alpha_{ij}t}.
\]

The event $i\in S_K$ means that at most $K-1$ items precede $i$ in the draft ranking. If $A\subseteq H_i$ denotes the set of items that precede $i$, then $|A|\le K-1$. Multiplying the independent contributions over $j\neq i$, and then integrating against the density $e^{-t}$ of $E_i$, gives \eqref{eq:exact-integral}. The generating-function form \eqref{eq:exact-generating} is the same calculation with a marker $z$ for every item that precedes $i$.
\end{proof}

\begin{corollary}[Recovery of the $K=1$ formula]
For $K=1$,
\[
    A_1(p,q)
    =
    \sum_{i=1}^n
    \left(
    \sum_{j=1}^n
    \max\left\{\frac{p_j}{p_i},\frac{q_j}{q_i}\right\}
    \right)^{-1}.
\]
\end{corollary}

\begin{proof}
For $K=1$, only the empty set $A=\varnothing$ appears in \eqref{eq:exact-integral}. Hence the $i$th contribution is
\[
    \int_0^\infty
    \exp\left[-t\left(1+
    \sum_{j\in H_i}\beta_{ij}
    +
    \sum_{\substack{j\notin H_i\\j\neq i}}\alpha_{ij}
    \right)\right]dt.
\]
Since $j\in H_i$ exactly when $\beta_{ij}>\alpha_{ij}$, the denominator is
\[
    1+
    \sum_{j\neq i}\max\{\alpha_{ij},\beta_{ij}\}
    =
    \sum_{j=1}^n
    \max\left\{\frac{p_j}{p_i},\frac{q_j}{q_i}\right\}.
\]
\end{proof}

\begin{corollary}[Endpoint and monotonicity]
The sequence $A_K(p,q)$ is nondecreasing in $K$, and
\[
    A_n(p,q)=1.
\]
\end{corollary}

\begin{proof}
The event $\{Y\in S_K\}$ is nested in $K$. When $K=n$, $S_K=\Omega$, so acceptance is certain.
\end{proof}

\subsection{Algorithm for exact evaluation}

The finite expansion of Theorem~\ref{thm:exact-acceptance} gives the following exact algorithm. The algorithm is exponential in the number of indices whose draft-to-target likelihood ratio exceeds that of $i$, but it is useful for moderate vocabulary sizes and for validating approximations.

\begin{algorithm}[h]
\caption{Exact shared-Gumbel Top-$K$ acceptance probability}
\label{alg:gumbel-exact}
\begin{algorithmic}[1]
\REQUIRE Target distribution $p\in\mathbb R^n$, draft distribution $q\in\mathbb R^n$, integer $K\in\{1,\ldots,n\}$.
\ENSURE $A_K(p,q)=\Pp\{Y\in S_K\}$.
\STATE $A\leftarrow 0$.
\FOR{$i=1$ to $n$}
    \STATE $\alpha_j\leftarrow p_j/p_i$ for all $j$, and $\beta_j\leftarrow q_j/q_i$ for all $j$.
    \STATE $H\leftarrow\{j\neq i:\beta_j>\alpha_j\}$.
    \STATE $L\leftarrow\{j\neq i:\beta_j\le \alpha_j\}$.
    \FOR{each subset $B\subseteq H$ with $|B|\le K-1$}
        \STATE $c_0\leftarrow \sum_{j\in L}\alpha_j+\sum_{j\in H\setminus B}\beta_j$.
        \FOR{each subset $C\subseteq B$}
            \STATE $d\leftarrow 1+c_0+\sum_{j\in C}\beta_j+\sum_{j\in B\setminus C}\alpha_j$.
            \STATE $A\leftarrow A+(-1)^{|C|}/d$.
        \ENDFOR
    \ENDFOR
\ENDFOR
\RETURN $A$.
\end{algorithmic}
\end{algorithm}

\subsection{Optimal coupling for without-replacement Top-$K$}\label{sec:optimal_topk}

Let $\mu_K$ denote the law of the unordered Plackett--Luce Top-$K$ set $S$ generated from the draft distribution $q$. We now ask for the largest possible acceptance probability over all couplings of $S\sim\mu_K$ and $Y\sim p$:
\[
    A_K^*(p,q)=\sup_{\gamma}\Pp_\gamma\{Y\in S\}.
\]

\begin{theorem}[Optimal multi-draft coupling as a max-flow/min-cut problem]
\label{thm:optimal-coupling}
Let $S\sim\mu_K$ be the Plackett--Luce Top-$K$ set under the draft distribution $q$, and let $Y\sim p$. Then
\begin{align}
    A_K^*(p,q)
    &=
    \min_{B\subseteq\Omega}
    \left[
    p(B)+\Pp\{S\not\subseteq B\}
    \right]
    \label{eq:opt-B}\\
    &=
    1-
    \sup_{C\subseteq\Omega}
    \left[
    p(C)-\Pp\{S\cap C\neq\varnothing\}
    \right]_+.
    \label{eq:opt-C}
\end{align}
\end{theorem}

\begin{proof}
Construct a bipartite flow network. The source is connected to each $K$-set $S$ with capacity $\mu_K(S)$. A set node $S$ is connected to item node $i$ with infinite capacity if and only if $i\in S$. Finally, item node $i$ is connected to the sink with capacity $p_i$. A feasible flow of value $a$ routes mass from realized draft sets to accepted target items contained in those sets. Thus the maximum flow equals $A_K^*(p,q)$.

By the max-flow/min-cut theorem, the optimal value is the minimum cut capacity. Consider a cut specified by a subset $B\subseteq\Omega$ of item nodes placed on the source side. To avoid cutting infinite-capacity edges, every set node $S$ on the source side must satisfy $S\subseteq B$. Hence the finite cut capacity is
\[
    p(B)+\sum_{S\not\subseteq B}\mu_K(S)
    =p(B)+\Pp\{S\not\subseteq B\}.
\]
Minimizing over $B$ proves \eqref{eq:opt-B}. Setting $C=B^c$ gives
\[
    p(B)+\Pp\{S\not\subseteq B\}
    =1-p(C)+\Pp\{S\cap C\neq\varnothing\}
    =1-\left(p(C)-\Pp\{S\cap C\neq\varnothing\}\right).
\]
The set $C=\varnothing$ gives zero inside the supremum, so the positive-part notation in \eqref{eq:opt-C} is harmless.
\end{proof}

\begin{remark}[Computability]
The max-flow formulation is exact and finite, but the literal graph has one left node for each $K$-subset of $\Omega$, i.e. $\binom{n}{K}$ set nodes. Therefore the exact method is polynomial in $\binom{n}{K}$, but exponential in $K$ when $K$ is part of the input. For fixed small $K$, enumerating ordered Plackett--Luce prefixes takes $O(n^K)$ time and is practical for moderate $n$. For language-model vocabulary sizes, this exact optimal computation is not directly scalable without additional structure, approximation, or sampling.
\end{remark}

\paragraph{Algorithmic description.}
The exact optimal-coupling computation has two conceptually separate steps. First, compute the unordered Plackett--Luce Top-$K$ law $\mu_K$ by summing the probabilities of all ordered prefixes that lead to the same set. Second, solve the min-cut dual in Theorem~\ref{thm:optimal-coupling}. In the implementation used for the experiments below, we do not explicitly run a generic max-flow routine; instead, we enumerate cuts directly using \eqref{eq:opt-C}. For each candidate obstruction set $C\subseteq\Omega$, we compute the amount of target mass $p(C)$ that wants to land in $C$, subtract the probability that a draft set intersects $C$, and keep the largest positive deficit. This gives
\[
    A_K^*(p,q)=1-\max_{C\subseteq\Omega}
    \left[p(C)-\sum_{S:S\cap C\neq\varnothing}\mu_K(S)\right]_+.
\]
The maximizing set $C$ is also useful diagnostically: it identifies the target region that is hardest for the without-replacement draft mechanism to cover.

\begin{algorithm}[h]
\caption{Exact optimal acceptance by Plackett--Luce enumeration and cut dual}
\label{alg:optimal-exact}
\begin{algorithmic}[1]
\REQUIRE Target distribution $p\in\mathbb R^n$, draft distribution $q\in\mathbb R^n$, integer $K$.
\ENSURE $A_K^*(p,q)$.
\STATE Initialize $\mu(S)\leftarrow 0$ for all $K$-subsets $S$.
\FOR{each ordered length-$K$ sequence $(i_1,\ldots,i_K)$ of distinct items}
    \STATE $w\leftarrow \prod_{r=1}^K q_{i_r}/\left(1-\sum_{s<r}q_{i_s}\right)$.
    \STATE $S\leftarrow\{i_1,\ldots,i_K\}$.
    \STATE $\mu(S)\leftarrow \mu(S)+w$.
\ENDFOR
\STATE $\delta\leftarrow 0$.
\FOR{each subset $C\subseteq\Omega$}
    \STATE $h\leftarrow \sum_{S:S\cap C\neq\varnothing}\mu(S)$.
    \STATE $\delta\leftarrow \max\{\delta,\sum_{i\in C}p_i-h\}$.
\ENDFOR
\RETURN $1-\delta$.
\end{algorithmic}
\end{algorithm}

\subsection{Small-scale numerical comparison}

The table below compares the exact shared-Gumbel acceptance $A_K$ with the exact optimal acceptance $A_K^*$ on random Dirichlet instances. Each row reports averages over independent random target-draft pairs $(p,q)$.

\begin{center}
\begin{tabular}{rrrrr}
\toprule
$n$ & $K$ & mean $A_K$ & mean $A_K^*$ & mean gap $A_K^*-A_K$\\
\midrule
6 & 1 & 0.4150 & 0.4697 & 0.0547\\
6 & 2 & 0.6216 & 0.6761 & 0.0545\\
6 & 3 & 0.7753 & 0.8204 & 0.0451\\
6 & 4 & 0.8476 & 0.8930 & 0.0453\\
6 & 5 & 0.9405 & 0.9668 & 0.0263\\
6 & 6 & 1.0000 & 1.0000 & 0.0000\\
\midrule
8 & 1 & 0.4007 & 0.4640 & 0.0633\\
8 & 2 & 0.5905 & 0.6533 & 0.0628\\
8 & 3 & 0.7170 & 0.7688 & 0.0517\\
8 & 4 & 0.7652 & 0.8064 & 0.0411\\
8 & 5 & 0.8504 & 0.8876 & 0.0372\\
8 & 6 & 0.9323 & 0.9624 & 0.0301\\
8 & 7 & 0.9188 & 0.9394 & 0.0206\\
8 & 8 & 1.0000 & 1.0000 & 0.0000\\
\bottomrule
\end{tabular}
\end{center}

These experiments suggest that the shared-Gumbel coupling is often close to the optimal without-replacement coupling on small random instances, but it is not generally optimal. The gap vanishes at $K=n$ and recovers the usual optimal-coupling gap behavior at $K=1$.

\begin{figure}[t]
    \centering
    \includegraphics[width=0.95\textwidth]{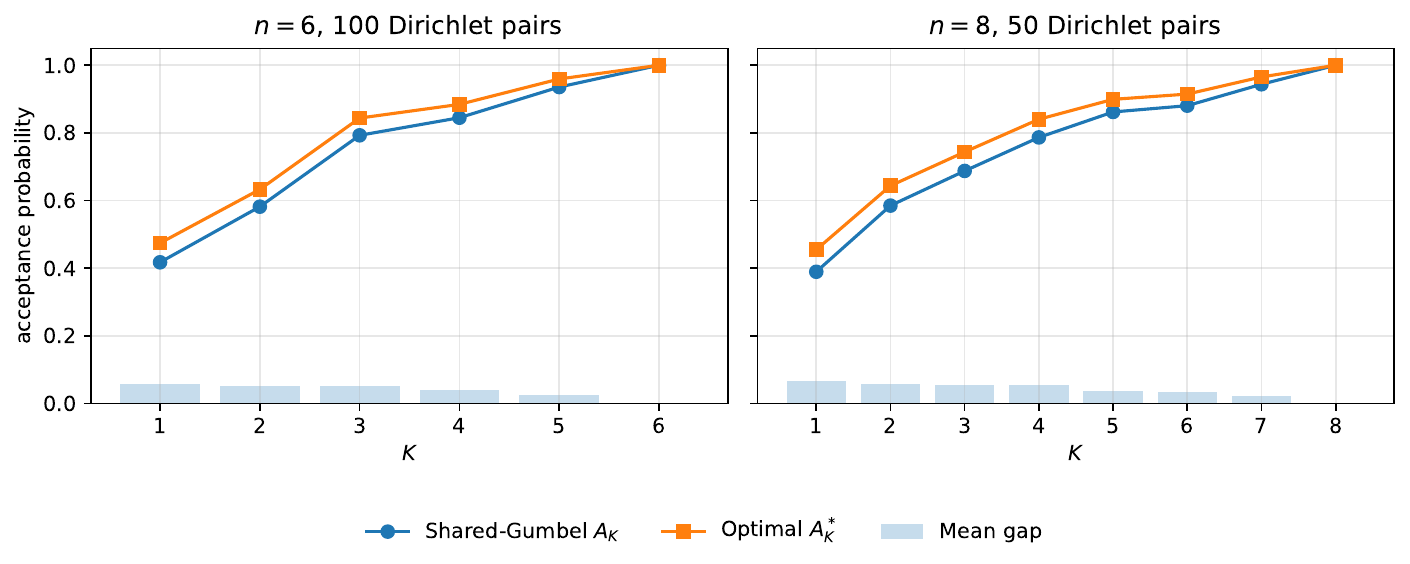}
    \caption{Exact small-scale comparison between the shared-Gumbel Top-$K$ acceptance probability $A_K$ and the optimal without-replacement acceptance probability $A_K^*$. The experiments use independent random Dirichlet target-draft pairs $(p,q)$ with concentration parameter $0.7$. Bars show the mean gap $A_K^*-A_K$.}
    \label{fig:topk-comparison}
\end{figure}

Figure~\ref{fig:topk-comparison} plots the same experiment. The shared-Gumbel curve tracks the optimal curve closely on these random instances, but there is a visible gap for intermediate $K$. The figure also illustrates the endpoint identity $A_n=A_n^*=1$.

\subsection{Comparison with optimal with-replacement drafts}

The preceding optimal-coupling benchmark uses a without-replacement draft set. A natural additional baseline is the optimal membership coupling when the $K$ drafts are sampled \emph{with replacement}, as in the membership-OT formulation of SpecTr~\cite{sun2023spectr}. In that setting the draft object is an iid tuple
\[
    T=(X_1,\ldots,X_K),
    \qquad X_r\stackrel{\mathrm{iid}}{\sim}q,
\]
and the acceptance event is
\[
    \{Y\in \{X_1,\ldots,X_K\}\}.
\]
This is a different draft law from the Plackett--Luce Top-$K$ set. Therefore a without-replacement algorithm can have an acceptance probability larger than the optimal with-replacement acceptance probability without contradicting optimality: the feasible couplings are being optimized over different draft distributions.

\begin{theorem}[Optimal with-replacement membership coupling]
\label{thm:optimal-wr}
Let $T=(X_1,\ldots,X_K)$ with $X_r\stackrel{\mathrm{iid}}{\sim}q$, and let $Y\sim p$. The largest possible acceptance probability over all couplings of $T$ and $Y$ is
\begin{align}
    A_{K,\mathrm{wr}}^*(p,q)
    &=
    1-
    \sup_{C\subseteq\Omega}
    \left[
        p(C)-\Pp\{\{X_1,\ldots,X_K\}\cap C\neq\varnothing\}
    \right]_+ \notag\\
    &=
    1-
    \sup_{C\subseteq\Omega}
    \left[
        p(C)-\left(1-(1-q(C))^K\right)
    \right]_+ .
    \label{eq:wr-opt}
\end{align}
\end{theorem}

\begin{proof}
The proof is the same max-flow/min-cut argument as Theorem~\ref{thm:optimal-coupling}, except that the left nodes are now ordered tuples $t=(x_1,\ldots,x_K)$ with mass $\prod_{r=1}^K q_{x_r}$. A tuple node is connected to item $i$ exactly when $i\in\{x_1,\ldots,x_K\}$. The min-cut dual gives
\[
    1-
    \sup_{C\subseteq\Omega}
    \left[
        p(C)-\Pp\{\{X_1,\ldots,X_K\}\cap C\neq\varnothing\}
    \right]_+.
\]
For iid drafts, the probability of missing $C$ in all $K$ draws is $(1-q(C))^K$, so the hit probability is $1-(1-q(C))^K$.
\end{proof}

\begin{algorithm}[h]
\caption{Exact optimal acceptance for with-replacement drafts}
\label{alg:optimal-wr}
\begin{algorithmic}[1]
\REQUIRE Target distribution $p\in\mathbb R^n$, draft distribution $q\in\mathbb R^n$, integer $K$.
\ENSURE $A_{K,\mathrm{wr}}^*(p,q)$.
\STATE $\delta\leftarrow 0$.
\FOR{each subset $C\subseteq\Omega$}
    \STATE $p_C\leftarrow \sum_{i\in C}p_i$, $q_C\leftarrow \sum_{i\in C}q_i$.
    \STATE $h_C\leftarrow 1-(1-q_C)^K$.
    \STATE $\delta\leftarrow \max\{\delta,p_C-h_C\}$.
\ENDFOR
\RETURN $1-\delta$.
\end{algorithmic}
\end{algorithm}

For small vocabularies we can evaluate \eqref{eq:wr-opt} exactly by enumerating subsets $C$. The experiments below compare three quantities on the same random target-draft pairs $(p,q)$: the exact shared-Gumbel without-replacement acceptance $A_K$, the optimal without-replacement acceptance $A_K^*$, and the optimal with-replacement acceptance $A_{K,\mathrm{wr}}^*$.

\begin{center}
\begin{tabular}{rrrrrrr}
\toprule
$n$ & $K$ & mean $A_K$ & mean $A_K^*$ & mean $A_{K,\mathrm{wr}}^*$ & mean $A_K-A_{K,\mathrm{wr}}^*$ & frac. $A_K>A_{K,\mathrm{wr}}^*$\\
\midrule
8 & 1 & 0.4007 & 0.4640 & 0.4640 & -0.0633 & 0.000\\
8 & 2 & 0.5905 & 0.6533 & 0.6067 & -0.0163 & 0.300\\
8 & 3 & 0.7170 & 0.7688 & 0.6929 & 0.0242 & 0.667\\
8 & 4 & 0.7652 & 0.8064 & 0.7354 & 0.0298 & 0.767\\
8 & 5 & 0.8504 & 0.8876 & 0.7421 & 0.1083 & 0.900\\
8 & 6 & 0.9323 & 0.9624 & 0.7959 & 0.1364 & 0.900\\
8 & 7 & 0.9188 & 0.9394 & 0.7508 & 0.1680 & 0.833\\
8 & 8 & 1.0000 & 1.0000 & 0.8271 & 0.1729 & 0.767\\
\bottomrule
\end{tabular}
\end{center}


\begin{figure}[t]
    \centering
    \includegraphics[width=0.78\textwidth]{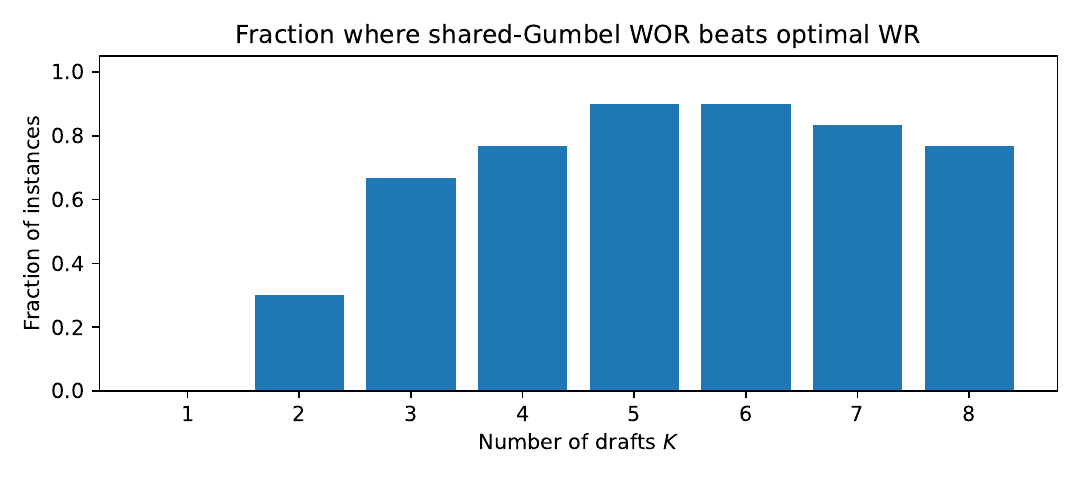}
    \caption{Fraction of random instances in which the shared-Gumbel without-replacement acceptance $A_K$ exceeds the optimal with-replacement acceptance $A_{K,\mathrm{wr}}^*$. The same experimental setup as Figure~\ref{fig:with-replacement-comparison} is used. The win fraction rises above $1/2$ for moderate $K$ and is high for larger $K$, reflecting the coverage advantage of sampling without replacement.}
    \label{fig:with-replacement-win-fraction}
\end{figure}

Figures~\ref{fig:with-replacement-comparison} and~\ref{fig:with-replacement-win-fraction} illustrate the main empirical point. For $K=1$ the with- and without-replacement draft laws coincide, so the optimal with-replacement curve equals the usual maximal-coupling benchmark and lies above shared Gumbel. For larger $K$, repeated samples reduce the coverage of iid with-replacement drafts, while Gumbel Top-$K$ enforces diversity by construction. Consequently the shared-Gumbel without-replacement acceptance can be larger than the optimal with-replacement acceptance, even though shared Gumbel remains below the optimal without-replacement curve. Figure~\ref{fig:with-replacement-win-fraction} shows that this is not just a statement about averages: on a substantial fraction of the random instances, the shared-Gumbel without-replacement scheme outperforms the best possible with-replacement coupling.

Conducting a temperature sweep on the same setting as Figure~\ref{fig:with-replacement-win-fraction}, however, we see that the advantage shared-Gumbel without-replacement has over the best possible with-replacement coupling steadily decreases as temperature rises. We ran a temperature sweep over $T \in [0.25, 2.0]$. To isolate the effect of temperature, we drew a single set of $(p, q)$ pairs and tempered the same pairs at every value of $T$.

How often shared-Gumbel sampling without replacement acceptance exceeds optimal sampling with replacement:

\begin{table}[h]
\centering
\small
\begin{tabular}{lrr}
\toprule
$T$ & Win, $K{=}2$ & Win, $K{=}4$\\
\midrule
0.25 & 0.825 & 0.981\\
0.50 & 0.656 & 0.954\\
0.75 & 0.461 & 0.899\\
1.00 (Fig.~6) & 0.285 & 0.802\\
1.25 & 0.157 & 0.667\\
1.50 & 0.077 & 0.515\\
1.75 & 0.035 & 0.373\\
2.00 & 0.014 & 0.258\\
\bottomrule
\end{tabular}
\end{table}

For $K=2$, the win rate falls below $50\%$ at roughly $T=0.7$; for $K=4$, it does so near $T=1.5$. The coverage advantage is therefore strongest for low-temperature, peaked distributions and disappears fastest at small $K$. Note however that these lower temperature settings ($T \leq 1.0$) are where speculative decoding is practically used.

\section{Algorithms}

\subsection{Speculative Sampling}

\begin{algorithm}[H]
  \caption{Multi-round speculative sampling drafting}
  \label{Multi-round speculative sampling drafting}
  \begin{algorithmic}
    \STATE {\bfseries Input:} Draft distribution $q$, number of samples $k$
    \STATE $i \gets 1$
    \FOR{$i \leq k$}
        \STATE Sample $t_i \sim q$
        \STATE $q_i \gets q$
        \STATE $q(t_i) = 0$
        \STATE $q \gets norm(q)$
        \STATE $i \gets i + 1$
    \ENDFOR
    \STATE \RETURN $t_{1,... ,k}, q_{1,...,k}$
  \end{algorithmic}
\end{algorithm}

\begin{algorithm}[H]
  \caption{Multi-round speculative sampling verification}
  \label{Multi-round speculative sampling verification}
  \begin{algorithmic}
    \STATE {\bfseries Input:} Target distribution $p$, samples $t_{1,...,k}$, and distributions $q_{1,...,k}$ for each $i$ from 1 to $k$, where $t_i$ is sampled from $q_i$.
    \STATE $i \gets 1$
    \FOR{$i \leq k$}
        \STATE $r \gets U(0, 1)$
        \IF{$r < p(t_i) / q_i(t_i)$}
            \RETURN $t_i$
        \ENDIF
        \STATE $p \gets norm((p-q_i)_+)$
        \STATE $i \gets i + 1$
    \ENDFOR
    \STATE Sample $t \sim p$
    \STATE \RETURN $t$
  \end{algorithmic}
\end{algorithm}

\subsection{Greedy Speculative Sampling}

\begin{algorithm}[H]
  \caption{Greedy multi-round speculative sampling drafting}
  \label{Greedy multi-round speculative sampling drafting}
  \begin{algorithmic}
    \STATE {\bfseries Input:} Draft distribution $q$, number of samples $k$
    \STATE $i \gets 1$
    \FOR{$i \leq k$}
        \STATE $t_i \gets \text{argmax}_u q(u)$
        \STATE $q(t_i) = 0$
        \STATE $i \gets i + 1$
    \ENDFOR
    \STATE \RETURN $t_{1,... ,k}$
  \end{algorithmic}
\end{algorithm}

\begin{algorithm}[H]
  \caption{Greedy multi-round speculative sampling verification}
  \label{Greedy multi-round speculative sampling verification}
  \begin{algorithmic}
    \STATE {\bfseries Input:} Target distribution $p$, samples $t_{1,...,k}$
    \STATE $i \gets 1$
    \FOR{$i \leq k$}
        \STATE $r \gets U(0, 1)$
        \IF{$r < p(t_i) / 1$}
            \RETURN $\text{True}, t_i$
        \ENDIF
        \STATE $p(t_i) \gets 0$
        \STATE $p \gets norm(p)$
        \STATE $i \gets i + 1$
    \ENDFOR
    \STATE Sample $t \sim p$
    \STATE \RETURN $\text{False}, t$
  \end{algorithmic}
\end{algorithm}

\section{Other omitted proofs}

\subsection{Greedy Speculative Sampling Proofs}
\label{section:Greedy Speculative Sampling Proofs}

\begin{proposition}[Restating Proposition~\ref{thm:greedy upper bounded}]
\label{proof:greedy upper bounded}
Assume Algorithm~\ref{Greedy multi-round speculative sampling verification} verifies distinct draft candidates $x_1,\dots,x_k$ under target distribution $p$.
Then the unconditional probability that the algorithm accepts any draft candidate satisfies  $\Pr[\text{Flag}=\mathrm{True}] \le  \max_{\text{distinct} \{w_1,...,w_k\}} \sum_{i\in [k]}p(w_i).$
\end{proposition}
\begin{proof}
Let $p_0=p$ denote the original target distribution, and suppose the
distinct draft candidates verified by the algorithm are
$x_1,\dots,x_k$. For $i\in[k]$, define
\[
S_{i-1} := \sum_{j<i} p_0(x_j).
\]
After the algorithm rejects $x_1,\dots,x_{i-1}$, it sets their
probabilities to zero and renormalizes. Therefore the current
distribution, denoted $p_{i-1}$, satisfies
\[
p_{i-1}(x_i)
=
\frac{p_0(x_i)}{1-S_{i-1}}.
\]
The probability that the algorithm reaches round $i$ is the probability
that all previous candidates have been rejected:
\[
\prod_{j<i} \left(1-p_{j-1}(x_j)\right)
=
\prod_{j<i}
\left(
1-\frac{p_0(x_j)}{1-S_{j-1}}
\right)
=
\prod_{j<i}
\frac{1-S_j}{1-S_{j-1}}
=
1-S_{i-1}.
\]
Hence the unconditional probability that the algorithm accepts $x_i$ is
\[
\Pr[\text{accept }x_i]
=
\Pr[\text{reach round }i]\cdot p_{i-1}(x_i)
=
(1-S_{i-1})
\frac{p_0(x_i)}{1-S_{i-1}}
=
p_0(x_i).
\]
Since the events of accepting different draft candidates are disjoint,
\[
\Pr[\mathrm{Flag}=\mathrm{True}]
=
\sum_{i=1}^k \Pr[\text{accept }x_i]
=
\sum_{i=1}^k p_0(x_i).
\]
Finally, because $x_1,\dots,x_k$ are distinct,
\[
\sum_{i=1}^k p_0(x_i)
\le
\max_{\text{distinct }\{w_1,\dots,w_k\}}
\sum_{i=1}^k p_0(w_i).
\]
Since $p_0=p$, this gives
\[
\Pr[\mathrm{Flag}=\mathrm{True}]
\le
\max_{\text{distinct }\{w_1,\dots,w_k\}}
\sum_{i\in[k]} p(w_i).
\]
\end{proof}

\begin{proposition}[Restating Proposition~\ref{thm:greedy decreases with temperature}]
\label{proof:greedy decreases with temperature}
  Given a target probability distribution $p$ that is not uniform on its support, and 
  $1 \leq k < |\mathrm{supp}(p)|$. Then the upper bound $B_k(T)
    =
    \max_{\text{distinct} \{w_1,...,w_k\}}
    \sum_{i=1}^k p_T(w_i)$
  from Proposition~\ref{thm:greedy upper bounded} strictly decreases as the
  temperature $T$ increases.
\end{proposition}
\begin{proof}
Let $\mathrm{supp}(p)=\{v_1,\dots,v_n\}$, where
$n=|\mathrm{supp}(p)|$, and write
\[
p_T(w)
=
\frac{p(w)^{1/T}}{\sum_{v\in \mathrm{supp}(p)} p(v)^{1/T}}.
\]
Since temperature scaling preserves the ordering of probabilities, we may
index the support so that
\[
p(v_1)\ge p(v_2)\ge \cdots \ge p(v_n)>0.
\]
Then
\[
B_k(T)=\sum_{i=1}^k p_T(v_i).
\]

Set $\alpha=1/T$. It suffices to show that
\[
F_k(\alpha)
:=
\frac{\sum_{i=1}^k p(v_i)^\alpha}
{\sum_{j=1}^n p(v_j)^\alpha}
\]
is strictly increasing in $\alpha$, since increasing $T$ decreases
$\alpha$.

Let
\[
A(\alpha)=\sum_{i=1}^k p(v_i)^\alpha,
\qquad
Z(\alpha)=\sum_{j=1}^n p(v_j)^\alpha.
\]
Then $F_k(\alpha)=A(\alpha)/Z(\alpha)$, and
\[
\frac{d}{d\alpha}\log F_k(\alpha)
=
\frac{A'(\alpha)}{A(\alpha)}
-
\frac{Z'(\alpha)}{Z(\alpha)}.
\]
Equivalently,
\[
\frac{d}{d\alpha}\log F_k(\alpha)
=
\sum_{i=1}^k
\frac{p(v_i)^\alpha}{A(\alpha)}\log p(v_i)
-
\sum_{j=1}^n
\frac{p(v_j)^\alpha}{Z(\alpha)}\log p(v_j).
\]
The first term is the average of $\log p(v)$ over the top-$k$ elements,
weighted proportionally to $p(v)^\alpha$. The second term is the
corresponding average over the whole support.

Because $v_1,\dots,v_k$ are the $k$ largest-probability elements, every
$\log p(v_i)$ with $i\le k$ is at least every $\log p(v_j)$ with
$j>k$. Moreover, since $p$ is not uniform on its support and
$k<n$, the top-$k$ set cannot have the same weighted average as the
entire support. Hence
\[
\frac{A'(\alpha)}{A(\alpha)}
>
\frac{Z'(\alpha)}{Z(\alpha)}.
\]
Therefore
\[
\frac{d}{d\alpha}\log F_k(\alpha)>0,
\]
so $F_k(\alpha)$ is strictly increasing in $\alpha$.

Since $\alpha=1/T$ is strictly decreasing in $T$, it follows that
\[
B_k(T)=F_k(1/T)
\]
is strictly decreasing as $T$ increases.
\end{proof}

\subsection{Dynamic Draft Tree Proofs}
\label{section:Dynamic Draft Tree Proofs}

\begin{figure}
  \centering
  \includegraphics[width=0.5\columnwidth]{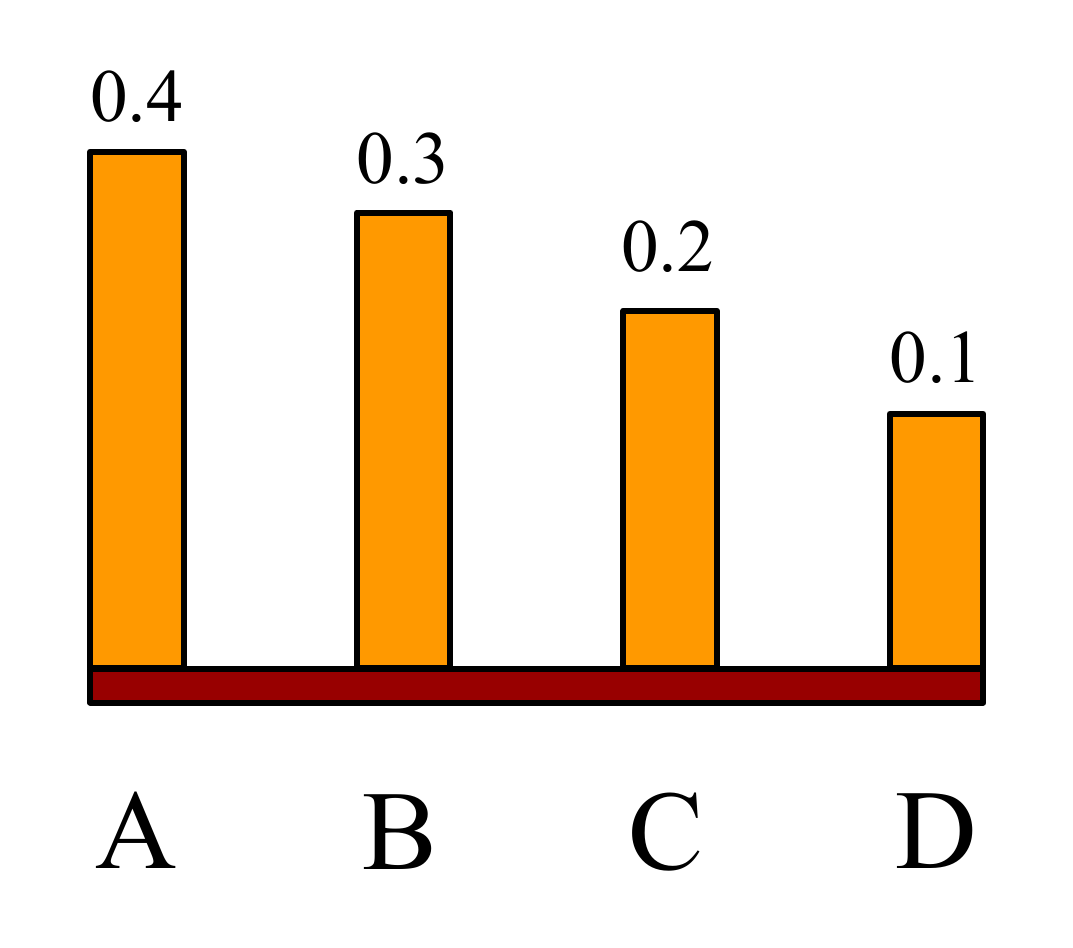}
  \caption{Example probability distribution used for proofs}
  \label{Example Probability Distribution}
\end{figure}

\begin{proposition}[Restating Proposition~\ref{thm:reranking generally alters probability}]
\label{proof:reranking generally alters probability}
    Let \(q\) be a non-greedy draft distribution, let $x_{1,\cdots,k}$ be \(k>1\) tokens sampled without replacement from \(q\), and let $X \coloneqq \text{argmax}_{x \in \{x_{1,\cdots,k}\}} q(x)$
    denote the first draft token after reranking the sampled tokens by draft probability with ties broken by any fixed deterministic rule.
    Then \(X\) does not follow the original draft distribution \(q\); that is, $X \not\sim q.$
\end{proposition}
\begin{proof}
Let $M = \{i : q_i = \max_j q_j\}$ be the set of maximum-probability tokens
under the draft distribution.
Since $q$ is non-greedy, there exists some token $u \notin M$ with $q_u > 0$.
Under the original draft distribution,
\[
\Pr(X_1 \in M) = q(M),
\]
where $q(M)=\sum_{i\in M} q_i$.

After sampling $k>1$ tokens and reranking by draft probability, the first
verification candidate lies in $M$ whenever at least one token from $M$ appears
among the sampled tokens. Therefore,
\[
\Pr(X \in M)
=
\Pr(S_k \cap M \neq \emptyset).
\]
The event $\{X_1 \in M\}$ is contained in $\{S_k \cap M \neq \emptyset\}$.
Moreover, the containment is strict because for any $u \notin M$ with $q_u>0$,
\[
\Pr(X_1=u,\ X_2\in M)
=
q_u \frac{q(M)}{1-q_u}
>0.
\]
Thus,
\[
\Pr(X \in M) > q(M) = \Pr(X_1 \in M).
\]
Hence the marginal distribution of the first verification candidate differs from
the original draft distribution $q$.
\end{proof}

\begin{proposition}[Restating Proposition~\ref{thm:naive computation is exponential}]
\label{proof:naive computation is exponential}
    Let \(q\) be a non-greedy draft distribution, let $x_{1,\cdots,k}$ be \(k>1\) tokens sampled without replacement from \(q\), and let \(X\) denote the first draft token after reranking the sampled tokens by draft probability: $X \coloneqq \text{argmax}_{x \in \{x_{1,\cdots,k}\}} q(x)$

with ties broken by any fixed deterministic rule.

Then, for any \(v\in\mathcal{V}\),
\[
\Pr(X=v)
=
\sum_{\substack{x_{1,\cdots,k}\in \mathcal{V}_{\neq}^k\\
v=\text{argmax}_{x\in x_{1,\cdots,k}} q(x)}}
\Pr(X_1=x_{1},\ldots,X_k=x_{k}),
\]
where $\mathcal{V}_{\neq}^k
\coloneqq
\{x_{1,\cdots,k}\in\mathcal{V}^k : x_{i}\neq x_{j} \text{ for } i\neq j\}.$

A naive exact computation of this marginal by direct enumeration therefore sums over
\[
\left|\mathcal{V}_{\neq}^k\right|
=
\frac{|\mathcal{V}|!}{(|\mathcal{V}|-k)!}
\]
ordered draft samples, which is \(O(|\mathcal{V}|^k)\).
\end{proposition}
\begin{proof}
Let
\[
\mathcal{A}_v
\coloneqq
\left\{
(x_1,\dots,x_k)\in \mathcal{V}_{\neq}^k
:
v=\argmax_{x\in\{x_1,\dots,x_k\}} q(x)
\right\},
\]
where ties are broken according to the fixed deterministic rule.

Since the draft tokens are sampled without replacement, every possible
ordered sample \((X_1,\dots,X_k)\) lies in \(\mathcal{V}_{\neq}^k\).
Moreover, the reranked output \(X\) is a deterministic function of the
ordered sample \((X_1,\dots,X_k)\). Therefore the event \(\{X=v\}\) can be
written as the disjoint union
\[
\{X=v\}
=
\bigsqcup_{(x_1,\dots,x_k)\in \mathcal{A}_v}
\{X_1=x_1,\dots,X_k=x_k\}.
\]
Taking probabilities and using finite additivity gives
\[
\Pr(X=v)
=
\sum_{(x_1,\dots,x_k)\in \mathcal{A}_v}
\Pr(X_1=x_1,\dots,X_k=x_k).
\]
Equivalently,
\[
\Pr(X=v)
=
\sum_{\substack{x_{1,\cdots,k}\in \mathcal{V}_{\neq}^k\\
v=\argmax_{x\in x_{1,\cdots,k}} q(x)}}
\Pr(X_1=x_1,\ldots,X_k=x_k).
\]

It remains to count the number of ordered draft samples that a naive
enumeration ranges over. The first token can be chosen in
\(|\mathcal{V}|\) ways, the second in \(|\mathcal{V}|-1\) ways, and so on,
until the \(k\)-th token, which can be chosen in
\(|\mathcal{V}|-k+1\) ways. Hence
\[
\left|\mathcal{V}_{\neq}^k\right|
=
|\mathcal{V}|(|\mathcal{V}|-1)\cdots(|\mathcal{V}|-k+1)
=
\frac{|\mathcal{V}|!}{(|\mathcal{V}|-k)!}.
\]
For fixed \(k\), this quantity is \(O(|\mathcal{V}|^k)\), since
\[
\frac{|\mathcal{V}|!}{(|\mathcal{V}|-k)!}
=
\prod_{i=0}^{k-1} (|\mathcal{V}|-i)
\le
|\mathcal{V}|^k.
\]
Thus a naive exact computation by direct enumeration sums over
\(O(|\mathcal{V}|^k)\) ordered draft samples.
\end{proof}

\begin{proposition}
  \label{thm:reranking alters probability}
  The reranking phase of EAGLE 2 may alter the probability distribution of draft tokens.
\end{proposition}
\begin{proof} 
This is best shown through an example. Consider a top-2 expansion with the probability distribution in Figure \ref{Example Probability Distribution} as the draft probability $q$ of our first layer. Given that the reranking phase of dynamic draft trees sorts the candidates in order of value (which in this case is just the draft probability), the probability that the first candidate is any one of these draft tokens is not equal to their draft probability.

For a draft token to be the first candidate, no other token with a higher value than it can be chosen for the top-k expansion alongside it. Thus for $t$ to be our first candidate amongst our 2 sampled tokens $X_1,X_2$ 
$$P(t\text{ chosen as next candidate}) = P(t\in\{X_1,X_2\} \text{ and $t$ is the highest-value token among them}).$$

If the set of tokens with a lower value than $t$ is defined as $L_t$,
$$L_t = \{q(i) < q(t)\}$$
Then $t$ is the next candidate if $t$ is one of the first 2 samples and the other sampled token is in $L_t$.

This probability is
$$\sum_{a\in L_t}(q(t)\frac{q(a)}{1-q(t)} + q(a)\frac{q(t)}{1-q(a)}).$$

Thus the actual probability each token is chosen as next candidate is:
\[
\begin{aligned}
P(A\text{ chosen as next candidate})
&= \left(0.4 \times \frac{0.3}{0.6} + 0.3 \times \frac{0.4}{0.7}\right) \\
&\quad + \left(0.4 \times \frac{0.2}{0.6} + 0.2 \times \frac{0.4}{0.8}\right) \\
&\quad + \left(0.4 \times \frac{0.1}{0.6} + 0.1 \times \frac{0.4}{0.9}\right)\\
&\quad \approx 0.716
\end{aligned}
\]
\[
\begin{aligned}
P(B\text{ chosen as next candidate})
&= \left(0.3 \times \frac{0.2}{0.7} + 0.2 \times \frac{0.3}{0.8}\right) \\
&\quad + \left(0.3 \times \frac{0.1}{0.7} + 0.1 \times \frac{0.3}{0.9}\right)\\
&\quad \approx 0.237
\end{aligned}
\]
\[
\begin{aligned}
P(C\text{ chosen as next candidate})
&= \left(0.2 \times \frac{0.1}{0.8} + 0.1 \times \frac{0.2}{0.9}\right) \\
&\quad \approx 0.047
\end{aligned}
\]
$$P(D\text{ chosen as next candidate})=0$$
Note that the probability $D$ is chosen as next candidate is 0 because there are no tokens in the $L_D$ set.

This is substantially different from the original draft distribution, biasing towards tokens with higher draft probability. If verification uses the original draft distribution, we will be heavily biasing towards these higher-probability tokens unintentionally.
\end{proof}

\begin{proposition}
  \label{thm:recovering is exponential}
  For top-$k$ expansion with a vocabulary of size $V$, recovering the probability distribution of the next candidate through naive enumeration takes approximately $O(kV^k)$ computational complexity.
\end{proposition}
\begin{proof} 
Generalizing the process of recovering the actual probability of sampling the next candidate from Proposition \ref{thm:reranking alters probability}, let the vocabulary be $t_1,...,t_V$ and the corresponding probability distribution be $p = (p(t_1),...,p(t_V))$. For token $t$, define
$$L_t=\{t_i:p(t_i)<p(t)\}.$$
Then given that
$$P(t\text{ chosen as next candidate}) = P(t\in\{X_1,...,X_k\} \text{ and $t$ is the highest-value token among them}),$$
the probability that $t$ is among the first $k$ samples without replacement and is the highest-probability token among them is found by summing over all length-$k$ samples with $t$ where all other tokens have probabilities less than $p(t)$.
\[
\begin{aligned}
P(t\text{ chosen as next candidate})
&= \sum_{(x_1,...,x_k) \text{ distinct},t \in (x_1,...,x_k), x_j\in L_t \cup \{t\}}\prod_{j=1}^k\frac{p(x_r)}{1 - \sum_{l=1}^{r-1}p(x_l)} \\
&\quad = \sum_{r=1}^k \sum _{(x_1,...,x_{k-1}) \in L_t \text{ distinct}} \prod_{j=1}^k\frac{p(y_j)}{1 - \sum_{l=1}^{j-1}p(y_l)}
\end{aligned}
\]
where $y_r = t$ and the remaining $y$ values are the ordered tokens $(x_1,...,x_{k-1})$.

If we let $m_t=|L_t|$, the number of ordered sequences to check is
$$k\times m_t(m_t - 1)...(m_t-k+2)=k\frac{m_t!}{(m_t-k+1)!}.$$
Including the $O(k)$ cost of evaluating each sequence, the computational cost for one $t$ is
$$O(k^2 \frac{m_t!}{(m_t-k+1)!}).$$
For all tokens, the total cost is
$$O(k^2 \sum_{t=1}^V \frac{m_t!}{(m_t-k+1)!})\approx O(kV^k).$$
\end{proof}

\subsection{Gumbo Proofs}
\label{section:Gumbo Proofs}

\begin{proposition}[Restating Proposition~\ref{thm:gumbo drafting}]
\label{proof:gumbo drafting}
  The output distribution of output tokens $x_{1,\cdots,k}$ of Gumbo multi-round drafting (Algorithm \ref{alg:gumbo-drafting}) is distributed as a sample of $k$ tokens drawn without replacement from the draft distribution $q$ [Theorem~1 of \citet{Kool2019StochasticBA}].
\end{proposition}
\begin{proof}
Let \(G_w\), for \(w\in\mathcal{V}\), be independent
\(\mathrm{Gumbel}(0,1)\) random variables. The algorithm returns the
ordered top-\(k\) elements of the perturbed scores
\[
\log q_w + G_w.
\]
Since the \(G_w\)'s are continuous, ties occur with probability zero.

We first rewrite the Gumbel perturbations using exponential random
variables. If \(E_w\sim \mathrm{Exp}(1)\), then
\[
-\log E_w \sim \mathrm{Gumbel}(0,1).
\]
Thus we may write \(G_w=-\log E_w\), giving
\[
\log q_w + G_w
=
\log q_w - \log E_w
=
-\log\left(\frac{E_w}{q_w}\right).
\]
Therefore, ordering tokens by decreasing \(\log q_w+G_w\) is equivalent to
ordering them by increasing
\[
T_w \coloneqq \frac{E_w}{q_w}.
\]
For every \(w\) with \(q_w>0\), we have
\[
T_w \sim \mathrm{Exp}(q_w),
\]
and the random variables \(\{T_w\}_{w\in\mathrm{supp}(q)}\) are
independent.

Now consider the ordered top-\(k\) output
\[
(x_1,\dots,x_k).
\]
In an exponential race, the probability that the first arrival is token
\(x_1\) is
\[
\Pr(x_1 \text{ is first})
=
\frac{q(x_1)}{\sum_{w\in\mathrm{supp}(q)}q(w)}
=
q(x_1).
\]
Conditioned on \(x_1\) arriving first, the memoryless property of
exponential random variables implies that the remaining arrival times are
again independent exponentials with rates \(\{q(w):w\neq x_1\}\).
Therefore,
\[
\Pr(x_2 \text{ is second}\mid x_1 \text{ is first})
=
\frac{q(x_2)}{1-q(x_1)}.
\]
Iterating this argument, for any distinct
\(x_1,\dots,x_k\in\mathrm{supp}(q)\),
\[
\Pr\bigl(\operatorname{arg\text{-}top}_k(\log q_w+G_w)
=(x_1,\dots,x_k)\bigr)
=
\prod_{i=1}^k
\frac{q(x_i)}
{1-\sum_{j<i}q(x_j)}.
\]
This is exactly the probability of drawing \(k\) tokens sequentially
without replacement from the draft distribution \(q\): at each step, the
next token is sampled from \(q\) restricted to the tokens not previously
selected and then renormalized.

Hence the output
\[
x_{1,\dots,k}
=
\operatorname{arg\text{-}top}_k{}_{w\in\mathcal{V}}
(\log q_w+G_w)
\]
is distributed as a sample of \(k\) tokens drawn without replacement from
\(q\), as stated by the Gumbel-top-\(k\) trick
\citep[Theorem~1]{Kool2019StochasticBA}.
\end{proof}

\begin{proposition}[Restating Proposition~\ref{thm:gumbo verification}]
\label{proof:gumbo verification}
    Let $y$ denote the token output of Gumbo multi-round verification (Algorithm~\ref{alg:gumbo-verification}). Then $y \sim p$. Moreover, Gumbo multi-round verification is \textit{drafter-invariant} \cite{rowan2026listleveldistributioncouplingapplications}, i.e., the verification algorithm does not require the draft probabilities as inputs.
\end{proposition}
\begin{proof}
The verification algorithm defines
\[
y
=
\argmax_{w\in\mathcal{V}}\{\log p(w)+G_w\},
\]
where the random variables \(\{G_w\}_{w\in\mathcal{V}}\) are i.i.d.
\(\mathrm{Gumbel}(0,1)\). By the Gumbel-max trick, for every
\(v\in\mathcal{V}\),
\[
\Pr(y=v)
=
\Pr\left(
\log p(v)+G_v
\ge
\log p(w)+G_w
\text{ for all } w\in\mathcal{V}
\right)
=
p(v).
\]
Hence \(y\sim p\).

The algorithm then returns
\[
\left(\mathbf{True}\{y\in\{x_1,\dots,x_k\}\},\,y\right).
\]
This membership test can affect only the Boolean acceptance flag, not the
token \(y\) itself. Therefore the token returned by verification has
marginal distribution \(p\), regardless of the draft candidates
\(x_1,\dots,x_k\).

Finally, the verification step uses only the target distribution \(p\),
the candidate set \(\{x_1,\dots,x_k\}\), and the shared Gumbel variables
\(\{G_w\}_{w\in\mathcal{V}}\). It never evaluates or requires the draft
probabilities \(q(x_i)\) or \(q(w)\). Thus Gumbo multi-round verification
is drafter-invariant in the sense of
\citet{rowan2026listleveldistributioncouplingapplications}.
\end{proof}

\begin{proposition}[Restating Proposition~\ref{thm:gumbo complexity}]
  \label{proof:gumbo complexity}
  Gumbo drafting (Algorithm~\ref{alg:gumbo-drafting}) and verification (Algorithm~\ref{alg:gumbo-verification}) both have $O(|\mathcal{V}|)$ storage and computational complexity.
\end{proposition}
\begin{proof}
Let \(n=|\mathcal{V}|\).

In Gumbo drafting, the algorithm computes one perturbed score
\[
\log q(w)+G_w
\]
for each \(w\in\mathcal{V}\), and then returns the top \(k\) tokens by
these scores. Storing the Gumbel variables, or equivalently the perturbed
scores, requires \(O(n)\) storage. The scores can be computed by one pass
over the vocabulary, which costs \(O(n)\) time. The top \(k\) elements can
also be maintained during this pass using a size-\(k\) priority queue,
requiring \(O(n\log k)\) time and \(O(k)\) additional storage. Since
\(k\le n\), the storage is \(O(n)\); when \(k\) is treated as fixed, or
when a linear-time selection routine is used, the computational cost is
\(O(n)\).

In Gumbo verification, the algorithm computes
\[
\log p(w)+G_w
\]
for each \(w\in\mathcal{V}\) and takes the maximum. This requires one pass
over the vocabulary, so the computational cost is \(O(n)\). The algorithm
must store the shared Gumbel variables, or equivalently access the same
Gumbel variables used during drafting, which requires \(O(n)\) storage.
The maximization itself uses only \(O(1)\) additional storage.

Thus both Gumbo drafting and Gumbo verification require \(O(|\mathcal{V}|)\)
storage. Their computations are linear in the vocabulary size, up to the
standard top-\(k\) selection step in drafting, which is \(O(|\mathcal{V}|)\)
for fixed \(k\) or with linear-time selection. Therefore both algorithms
have \(O(|\mathcal{V}|)\) storage and computational complexity.
\end{proof}

\section{Dynamic Draft Trees}

\begin{algorithm}[H]
  \caption{Dynamic Draft Tree Reranking}
  \label{alg:Dynamic Draft Tree Reranking}
  \begin{algorithmic}
    \STATE {\bfseries Input:} Samples $x^{(1),\cdots,(k)}$, global acceptance rate estimator $\hat{V}_i$
    \STATE $z^{(1),\cdots,(k)} \gets \text{argsort}(V_{x^{(1)}}, \cdots, V_{x^{(k)}})$
    \STATE \RETURN $z^{(1),\cdots,(k)}$
  \end{algorithmic}
\end{algorithm}

\begin{algorithm}[H]
  \caption{Dynamic Draft Tree Single Layer Reranking}
  \label{alg:Dynamic Draft Tree Single Layer Reranking}
  \begin{algorithmic}
    \STATE {\bfseries Input:} Samples $x^{(1),\cdots,(k)}$, draft distribution $q$
    \STATE $z^{(1),\cdots,(k)} \gets \text{argsort}(q({x^{(1)}}), \cdots, q({x^{(k)}}))$
    \STATE \RETURN $z^{(1),\cdots,(k)}$
  \end{algorithmic}
\end{algorithm}

As introduced by \citet{eagle2}, dynamic draft trees primarily consist of an expansion and reranking phase. \sysname{} specifically focuses on the reranking phase and how it affects the marginal distribution when the drafters are not sampled greedily.

The algorithm for reranking for a full draft tree and abstracted to a single layer is shown in Algorithms~\ref{alg:Dynamic Draft Tree Reranking} and \ref{alg:Dynamic Draft Tree Single Layer Reranking}. Note that with Algorithm~\ref{alg:Dynamic Draft Tree Single Layer Reranking} in a greedy setting, $x^{(1),\cdots,(k)} = z^{(1),\cdots,(k)}$ trivially.

\section{Ablations}

\subsection{Attribution of the Empirical Gains}
\label{Ablations: Attribution of the Empirical Gains}
We ran an ablation to separate the effects of draft-tree sampling, Gumbel-score tree expansion, and Gumbel-score tree ranking. Note that Gumbel-score calibration includes both expansion and reranking/pruning the dynamic draft tree.

Acceptance length $\tau$ (mean over 16 seeds, MT-Bench; standard error $\le0.05$; DeepSeek-8B: first turn only):

\begin{tabular}{@{}llcccccc@{}}
\toprule
Model & $T$ & EAGLE & \shortstack{shared-Gumbel\\sampling/verification} & \shortstack{Gumbel\\expansion} & \shortstack{Gumbel\\reranking} & \shortstack{Gumbel\\calibration} & full \\
\midrule
LLaMA-3.1-8B & 1.0 & 4.10 & 4.46 & 4.20 & 4.35 & 4.38 & 4.99 \\
LLaMA-3.1-8B & 1.5 & 1.08 & 1.69 & 1.08 & 1.08 & 1.08 & 2.21 \\
DeepSeek-8B  & 1.0 & 4.67 & 4.68 & 4.81 & 4.91 & 5.05 & 5.04 \\
DeepSeek-8B  & 1.5 & 1.20 & 1.53 & 1.22 & 1.22 & 1.22 & 1.71 \\
Vicuna-13B   & 1.0 & 5.71 & 5.77 & 5.87 & 5.97 & 6.06 & 6.00 \\
Vicuna-13B   & 1.5 & 1.18 & 2.14 & 1.17 & 1.17 & 1.18 & 2.89 \\
\bottomrule
\end{tabular}

As seen in the table above, the importance of each of the components depends on temperature. At $T=1.0$, the majority of improvement comes from calibration, particularly Gumbel-score tree reranking, while at $T=1.5$, sampling contributes most of the gain, and combining it with calibration pushes the average acceptance length further.

\subsection{Underperformance on LLaMA 3.3 70B}
\label{Ablations: Underperformance on LLaMA 3.3 70B}
At $T=1.0$, the 70B target has substantially lower per-position entropy than the 8B target (80 MT-Bench questions $\times$ 2 turns $\times$ 16 seeds per model, verified positions; \sysname{} with persistent float64 noise, tree 60/8/10, temperature-only sampling, 512-token cap per turn, one NVIDIA B200 per process, warm-up passes excluded):

\begin{tabular}{@{}lcccc@{}}
\toprule
Target @ $T=1.0$ & mean $H$ & median $H$ & \% positions $H<0.01$ & median max-prob \\
\midrule
LLaMA-3.1-8B  & 1.006 & 0.287 & 31.1\% & 0.938 \\
LLaMA-3.3-70B & 0.168 & $7.9\times10^{-5}$ & 63.6\% & 1.000 \\
\bottomrule
\end{tabular}

The 70B distribution is therefore about $6\times$ sharper on average and effectively one-hot at most positions. This near-deterministic regime leaves less room for Gumbo’s stochastic draft selection to improve acceptance.

Moreover, at every matched target-entropy bin, the 70B draft distribution diverges more from its target than the 8B draft does in terms of total variation distance (TVD):

\begin{table}[h]
\centering
\begin{tabular}{lrrr}
\toprule
Target entropy (nats) & TVD 70B ($n$) & TVD 8B ($n$) & $\Delta$ (70B$-$8B)\\
\midrule
$<0.01$ & 0.127 (6883) & 0.082 (2976) & $+0.045$\\
0.01--0.1 & 0.389 (1093) & 0.155 (1377) & $+0.234$\\
0.1--0.5 & 0.473 (1301) & 0.256 (1620) & $+0.217$\\
0.5--1.0 & 0.490 (1158) & 0.349 (1741) & $+0.141$\\
1.0--2.0 & 0.614 (368) & 0.442 (1920) & $+0.172$\\
$>2.0$ & 0.730 (26) & 0.544 (2256) & $+0.186$\\
\bottomrule
\end{tabular}
\end{table}

Gumbo helps most when the target distribution is broad enough for stochastic sampling to matter. At $T=1.0$, LLaMA-3.3-70B is nearly deterministic at most positions, and its weaker draft-target agreement further reduces acceptance at matched entropy.

\subsection{Runtime and Memory Breakdown}
\label{Ablations: Runtime and Memory Breakdown}
We profiled LLaMA-3.1-8B with EAGLE-3 on a single H100 using MT-Bench at $T=1$ (60-token tree, depth 8, top-$k=10$).

Runtime per decode step (share of step; ms/step):

\begin{table}[h]
\centering
\small
\begin{tabular}{lrrl}
\toprule
Component & \% of step & ms/step & Attribution\\
\midrule
Target verification (Gumbel-max coupling) & 1.75\% & 1.04 & Gumbo\\
Gumbel generation & 0.14\% & 0.08 & Gumbo-added\\
Gumbel buffer indexing (slice/gather/perturb) & 0.48\% & 0.28 & Gumbo-added\\
Top-$k$ selection (draft sampler) & 1.80\% & 1.07 & shared w/ EAGLE\\
Tree construction / reranking & 5.54\% & 3.30 & shared w/ EAGLE\\
\midrule
Target forward (tree decoding) & 61.5\% & 36.7 & unavoidable\\
Drafter forward + KV update & 28.8\% & 17.2 & shared w/ EAGLE\\
\bottomrule
\end{tabular}
\end{table}

The operations added specifically by Gumbo—generating and indexing the shared Gumbel noise—take 0.57 ms, or about 1.2\% of each step. Coupled verification accounts for another 1.64\%, but it replaces EAGLE’s existing verification stage rather than adding a new stage. About 89\% of runtime remains in the target and drafter forward passes.

Gumbo adds about 6.60 MiB of persistent memory: 4.89 MiB for the reusable Gumbel buffer and 0.24 MiB for the draft-to-target ID map. This is approximately 0.039\% of the 16.7 GiB model-weight footprint. The buffer is allocated once and resampled in place.

\subsection{Degradation in High-Temperature}
\label{Ablations: Degradation in High-Temperature}
On both LLaMA-3.1-8B and Vicuna-13B, high-temperature coincides with greater draft-target mismatch and lower token acceptance. From $T=0.5$ to $T=1.5$, root TVD rises from 0.21 to 0.55 for LLaMA-3.1-8B and from 0.18 to 0.52 for Vicuna, while Gumbo’s token acceptance falls from 0.87 to 0.55 and from 0.90 to 0.66. The resulting shorter acceptance lengths also reduce speedup.

Gumbo high-temperature decomposition — LLaMA-3.1-8B (MT-Bench)
\begin{table}[h]
\centering
\small
\label{tab:f4-llama3.1-8b}
\begin{tabular}{@{}lcccc@{}}
\toprule
Metric & $T{=}0.5$ & $T{=}1.0$ & $T{=}1.25$ & $T{=}1.5$ \\
\midrule
Token-level \sysname{} acceptance & 0.87 & 0.82 & 0.64 & 0.55 \\
Draft$\leftrightarrow$target TVD (root) & 0.21 & 0.30 & 0.52 & 0.55 \\
Avg acceptance length --- \sysname{} & 6.18 & 4.99 & 2.73 & 2.21 \\
Avg acceptance length --- EAGLE-3 & 6.09 & 4.10 & 1.37 & 1.08 \\
Speedup vs AR --- \sysname{} & 3.69$\times$ & 2.98$\times$ & 1.66$\times$ & 1.36$\times$ \\
Speedup vs AR --- EAGLE-3 & 3.63$\times$ & 2.47$\times$ & 0.83$\times$ & 0.67$\times$ \\
Speedup \sysname{} vs EAGLE-3 & 1.02$\times$ & 1.21$\times$ & 2.00$\times$ & 2.03$\times$ \\
\bottomrule
\end{tabular}
\end{table}

Gumbo high-temperature decomposition for Vicuna-13B (MT-Bench)

\begin{table}[h]
\centering
\small
\label{tab:f4-vicuna13b}
\begin{tabular}{@{}lcccc@{}}
\toprule
Metric & $T{=}0.5$ & $T{=}1.0$ & $T{=}1.25$ & $T{=}1.5$ \\
\midrule
Token-level \sysname{} acceptance & 0.90 & 0.87 & 0.76 & 0.66 \\
Draft$\leftrightarrow$target TVD (root) & 0.18 & 0.23 & 0.43 & 0.52 \\
Avg acceptance length --- \sysname{} & 6.92 & 6.00 & 3.92 & 2.89 \\
Avg acceptance length --- EAGLE-3 & 6.86 & 5.71 & 2.66 & 1.18 \\
Speedup vs AR --- \sysname{} & 3.93$\times$ & 3.57$\times$ & 2.29$\times$ & 1.80$\times$ \\
Speedup vs AR --- EAGLE-3 & 4.03$\times$ & 3.52$\times$ & 1.61$\times$ & 0.74$\times$ \\
Speedup \sysname{} vs EAGLE-3 & 0.97$\times$ & 1.01$\times$ & 1.42$\times$ & 2.44$\times$ \\
\bottomrule
\end{tabular}
\end{table}

Gumbo still substantially extends the temperature range over which speculative decoding remains beneficial. At $T=1.5$, EAGLE-3 falls below the autoregressive baseline—0.67× on LLaMA-3.1-8B and 0.74× on Vicuna-13B—whereas Gumbo remains a net speedup at 1.36× and 1.80×, respectively.

\subsection{SGLang Throughput Gate}
\label{Ablations: SGLang Throughput Gate}

To mitigate the downsides of \sysname{} compared to autoregressive decoding at larger batch sizes, we implemented a one-way throughput gate. After a short warmup, it compares Gumbo’s throughput with a separately measured AR reference for the same configuration and falls back to AR when Gumbo is slower.

Gumbo speedup for LLaMA-3.1-8B for CNN/DM at $T=1.0$

\begin{table}[h]
\centering
\small
\begin{tabular}{@{}cccc@{}}
\toprule
Batch & Ungated/AR & Decision & Gated/AR \\
\midrule
8  & $0.77\times$ [0.61, 0.93] & Fall back (5/5) & $0.89\times$ [0.86, 0.91] \\
16 & $0.53\times$ [0.44, 0.62] & Fall back (5/5) & $0.84\times$ [0.83, 0.85] \\
32 & $0.35\times$ [0.30, 0.40] & Fall back (5/5) & $0.73\times$ [0.70, 0.75] \\
\bottomrule
\end{tabular}
\end{table}

Across this three-cell sweep, the gate raises mean throughput from $0.55\times$ to $0.82\times$ AR and improves the worst case from $0.35\times$ to $0.73\times$. The gate substantially limits the downside but does not provide a hard $1.00\times$ floor.

We note that Figure~\ref{fig:sglang} reflects both algorithmic and systems effects. Autoregressive decoding is more heavily engineered, while speculative decoding has an algorithmic advantage but lacks kernel level optimization to support dynamic draft trees. This actually gives more head-room for speculative decoding methods. Previously there was no reason to carefully optimize kernels for them. Our paper broadens the reach and adds to the community-wide effort in improving the implementation so there will be head-to-head fair comparisons soon. At the moment, we believe it is reasonable to compare with EAGLE under the same kernel-side support, so the comparison is informative on the algorithm side.

%

\end{document}